\documentclass[letterpaper]{article} 
\usepackage{aaai2027}  
\usepackage[hyphens]{url}  
\usepackage{graphicx} 
\usepackage{natbib}  
\usepackage{caption} 
\usepackage{algorithm}
\usepackage{algorithmic}

\usepackage{amsmath}
\usepackage{amssymb}
\usepackage{multirow}
\usepackage{subcaption}

\usepackage{newfloat}
\usepackage{listings}
\DeclareCaptionStyle{ruled}{labelfont=normalfont,labelsep=colon,strut=off} 
\floatstyle{ruled}
\newfloat{listing}{tb}{lst}{}
\floatname{listing}{Listing}

\usepackage{booktabs}

\title{ReSpecMo: Retrieval Spec-Motion Guided for Piano Hand Motion Generation}
\author{
    Shiyao Wu\textsuperscript{\rm 1},
    Zhisheng Han\textsuperscript{\rm 1},
    John Panneerselvam\textsuperscript{\rm 2},
    Feixiang Zhou\textsuperscript{\rm 3},\\
    Long Chen\textsuperscript{\rm 4},
    Rajeev Raman\textsuperscript{\rm 1},
    Zheheng Jiang\textsuperscript{\rm 1}\corresponding
}

\affiliations{
    \textsuperscript{\rm 1}University of Leicester, UK\\
    \textsuperscript{\rm 2}University of Exeter, UK\\
    \textsuperscript{\rm 3}University of Liverpool, UK\\
    \textsuperscript{\rm 4}Imperial College London, UK\\
    \{sw658, zh174, rr29, zj87\}@leicester.ac.uk, J.Panneerselvam@exeter.ac.uk,\\
    F.Zhou12@liverpool.ac.uk, lchen6@ic.ac.uk
}

\begin{document}

\maketitle


\begin{abstract}
3D piano hand motion generation is crucial for AI-based piano coaching, as it provides intuitive playing guidance through realistic visualization of hand gestures and finger movements.
Recent audio-to-hand motion generation methods adopt diffusion-based architectures to synthesize piano hand motions conditioned on audio inputs.
However, these diffusion-based methods lack temporal guidance, often producing implausible motions and exhibiting limited generalization to acoustically uncommon inputs.
To tackle this challenge, we propose \textbf{ReSpecMo}, a novel retrieval-augmented audio-to-motion framework that integrates retrieval guidance to improve robustness and motion generalization.
The framework comprises two key components: (1) Frame-level Spec–Motion Retrieval module that learns frame-level spectrogram and motion embedding space via frame-level contrastive learning, producing temporally aligned representations and enabling cross-modal retrieval between spectrograms and motion sequences, and  
(2) Retrieval Spec–Motion Guided Generation module that leverages the pre-trained retrieval module to construct a spectrogram–motion database, retrieves temporally aligned spec–motion features for a given audio input via spectrogram-to-motion retrieval, and integrates the retrieved features into the motion generator to provide relevant temporal guidance.
Extensive experiments demonstrate that ReSpecMo consistently outperforms existing state-of-the-art methods across multiple evaluation metrics and achieves the best performance on uncommon audio inputs. 
\end{abstract}

\begin{links}
    \link{Project}{https://respecmo.github.io/ReSpecMo/}
\end{links}

\section{Introduction}

Piano hand motion generation aims to synthesize natural 
and temporally accurate hand movements for intelligent 
piano tutoring, embodied music interaction, and virtual 
performance \cite{shlizerman2018audio, li2020learning, 
alexanderson2023listen, zhou2024mel, kim2025memorytalker, 
chen2024gesturecomposer}. Recent methods have improved 
motion realism and audio--motion synchronization 
\cite{gan2024pianomotion10m, liu2025separate, 
wang2024furelise, zakka2023robopianist}.
\begin{figure}[!t]
  \includegraphics[width=1.0\columnwidth]{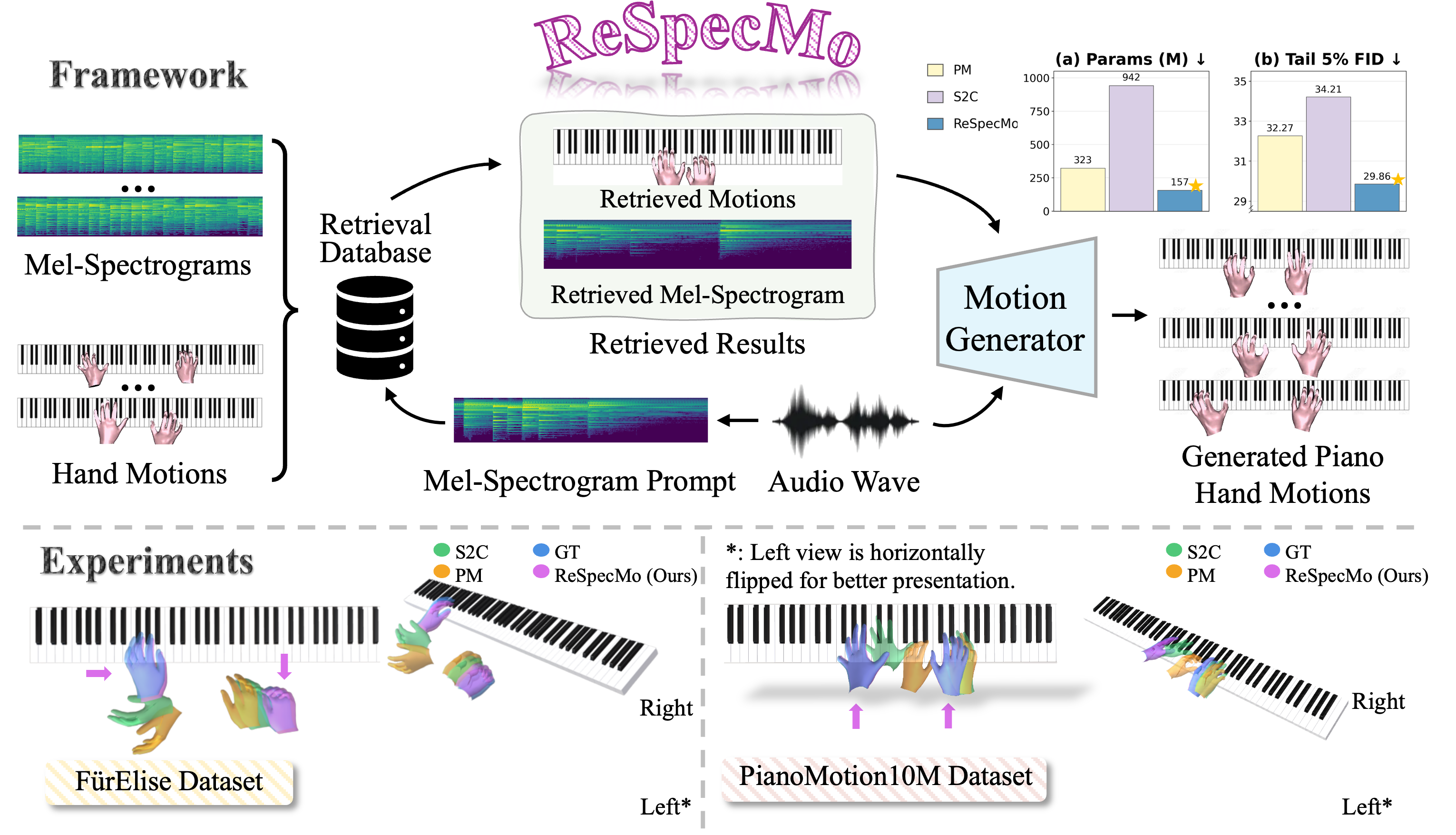}
    \caption{ReSpecMo leverages retrieved mel-spectrogram 
and motion features as temporal guidance for high-fidelity 
audio-driven 3D piano hand motion generation.}
    \label{fig_1}
    \vspace{-1.0em}
\end{figure}

Existing approaches mainly rely on diffusion-based generation. PianoMotion10M \cite{gan2024pianomotion10m} introduced the first benchmark model that generates hand motion by iteratively denoising motion sequences conditioned on audio. S2C \cite{liu2025separate} further models the left and right hands separately to capture their distinct dynamics. Despite promising results, these methods lack external motion guidance and fine-grained temporal guidance. Consequently, they may generalize poorly to acoustically uncommon inputs and produce implausible motions, as discussed in our analysis of uncommon data.

To address these limitations, we propose ReSpecMo, a retrieval-augmented framework for audio-driven piano hand motion generation, as shown in Fig.~\ref{fig_1}. ReSpecMo consists of a retrieval stage and a generation stage. In the retrieval stage, we introduce Frame-level Spec–Motion Retrieval (FSMR), which employs mel-spectrogram representations to preserve rich acoustic characteristics and applies frame-level contrastive learning to temporally align spectrogram and motion embeddings. 
The resulting temporally aligned embedding space enables fine-grained cross-modal retrieval between spectrograms and motion sequences.
For the generation stage, the learned embeddings are used to construct a spectrogram–motion database. 
Given an input audio sequence, ReSpecMo retrieves the most relevant spectrogram and motion embeddings and incorporates them into a retrieval-guided motion generator to provide relevant temporal guidance.
We evaluate ReSpecMo on the PianoMotion10M  \cite{gan2024pianomotion10m} and FürElise \cite{wang2024furelise} benchmarks. Extensive quantitative and qualitative experiments show that it outperforms existing methods in generation quality and generalizes more effectively to rare and acoustically uncommon inputs.

Our main contributions are threefold: \textbf{(1)} We propose ReSpecMo, a retrieval-augmented audio-to-motion framework that leverages retrieved multimodal features to improve generation robustness. \textbf{(2)} We introduce Frame-level Spec–Motion Retrieval (FSMR), which learns temporally aligned spectrogram and motion embeddings through frame-level contrastive learning for effective cross-modal retrieval. \textbf{(3)} Extensive qualitative and quantitative experiments demonstrate that ReSpecMo achieves state-of-the-art performance and strong generalization across both common and acoustically uncommon inputs.

\section{Related Work}
\label{sec:formatting}
\begin{figure*}[t]
    \centering
    \includegraphics[width=\textwidth]{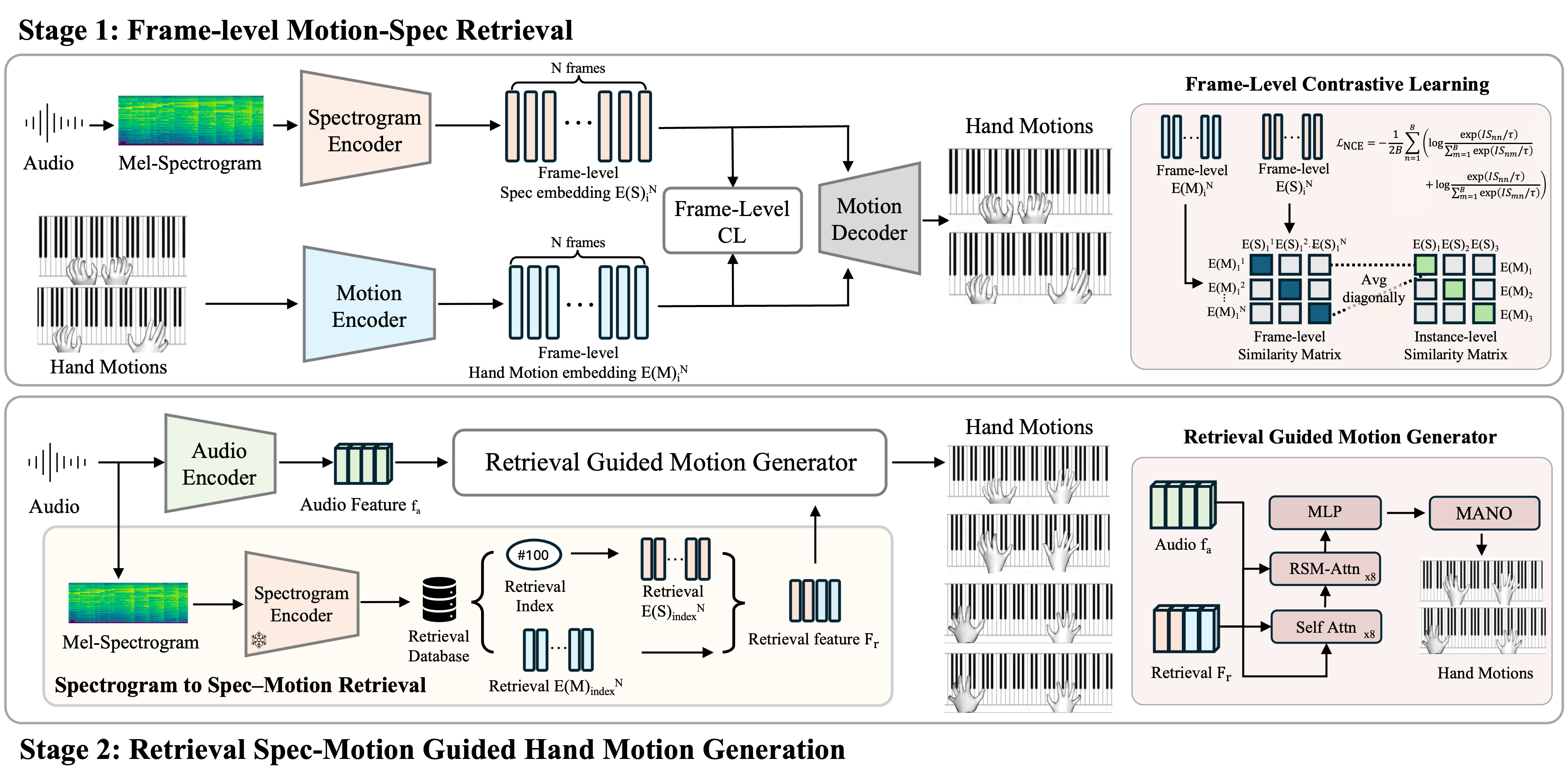}
    \caption{Overview of ReSpecMo. Stage 1: Frame-level 
Spec-Motion Retrieval learns temporally aligned spectrogram 
and motion embeddings via frame-level contrastive learning. 
Stage 2: Retrieval Spec-Motion Guided Hand Motion Generation 
integrates retrieved spec-motion features with audio features 
through the proposed Retrieval Spec-Motion Guided Attention module.}
    \label{fig:architecture}
    \vspace{-1.0em}
\end{figure*}
\subsection{Audio to Human Motion Generation}
Advances in 2D keypoint detection \cite{cao2017realtimemultiperson2dpose} have facilitated 2D skeleton synthesis \cite{ren2020self, shiratori2006dancing, ferreira2021learning}. Speech-driven 2D head generation focuses on synthesizing realistic facial and lip movements \cite{zakharov2019few, chen2019hierarchical, guo2021ad, ji2021audio, hong2022depth}. However, limited spatial information makes 2D representations less suitable for 3D character animation.

Recent studies have extended audio-driven generation to 3D motion. Music-driven full-body dance generation has been investigated using LSTMs \cite{tang2018dance, yalta2019weakly, zhuang2022music2dance}, GANs \cite{sun2020deepdance, ginosar2019learning}, Transformers \cite{li2021ai, huang2020dance, siyao2022bailando}, and diffusion models \cite{li2023finedance}. Speech-driven 3D facial animation has similarly attracted considerable attention \cite{cao2005expressive, cudeiro2019capture, tian2019audio2face, fan2022faceformer, zhang2021facial}. EmoTalk \cite{peng2023emotalk} supports emotion-controllable facial animation, while Tian \textit{et al.} \cite{tian2024emo} improve stability and expressiveness through speed and region-specific controllers.

Piano hand motion generation requires coordinated, 
fine-grained finger movements synchronized with musical 
rhythm and intensity. Early studies explored reinforcement 
learning for simulated piano playing 
\cite{xu2022towards, zakka2023robopianist}. 
PianoMotion10M \cite{gan2024pianomotion10m} introduced 
a large-scale benchmark and diffusion-based baseline, 
while S2C \cite{liu2025separate} separately models both 
hands. However, these methods remain less robust to 
acoustically uncommon inputs, motivating our 
retrieval-augmented framework.

\subsection{Retrieval Augmented Generation}
Retrieval-augmented generation incorporates relevant references into generative models to improve synthesis quality and generalization. In text-to-motion generation, ReMoDiffuse \cite{zhang2023remodiffuse} retrieves text--motion pairs using motion length and CLIP-based textual similarity \cite{radford2021learning}. MoRAG \cite{kalakonda2025morag} and ReMoGPT \cite{yu2025remogpt} further incorporate motion information to enable cross-modal retrieval. However, because text generally provides limited explicit temporal information, these methods primarily rely on global semantic similarity rather than fine-grained temporal alignment.

Retrieval has also been explored in audio-driven motion generation \cite{ferstl2021expressgesture, habibie2022motion, mughal2025retrieving}. Traditional approaches retrieve predefined motion units using statistical models \cite{bergmann2009gnetic, kucherenko2019analyzing, neff2008gesture}. ExpressGesture \cite{ferstl2021expressgesture} retrieves motions according to audio-predicted expressive attributes, while Habibie \textit{et al.} \cite{habibie2022motion} use nearest-neighbor search to obtain motion fragments as style or pose references. PESTalk \cite{han2025pestalk} retrieves motions based on audio-feature similarity. 
However, these methods retrieve acoustically similar database samples and use their paired motions as references, without explicitly modeling cross-modal audio--motion correspondence.
More recently, the retrieval strategy in Mughal et al.~\cite{mughal2025retrieving} is primarily text based: the audio is first transcribed, and a Large Language Model (LLM)~\cite{achiam2023gpt} is then employed to perform retrieval. Similarly, SemGesture~\cite{liu2025semgesture} relies on an Audio-LLM to interpret emotional content in the audio and combine it with given contextual information. In contrast to the above methods, fine-grained temporal alignment across modalities is essential for audio-to-hand motion generation. 
To this end, we introduce a frame-level spec–motion retrieval module trained with frame-level contrastive learning, which enforces temporal alignment between mel-spectrogram and motion embeddings and provides fine-grained retrieval guidance for subsequent motion generation.

\section{Proposed Method}
\subsection{Framework Overview}
Inspired by the recent retrieval-augmented generation (RAG) methods \cite{zhang2023remodiffuse, kalakonda2025morag, yu2025remogpt}, we propose a novel architecture that integrates retrieved motion and spectrogram embeddings for audio-to-motion generation, as illustrated in Figure \ref{fig:architecture}. 
However, existing RAG frameworks in the motion domain \cite{zhang2023remodiffuse, kalakonda2025morag, yu2025remogpt} are limited to text-to-motion generation and primarily emphasize global semantic retrieval, without modeling fine-grained temporal alignment between modalities.
To address this limitation, our method proposes frame-level spec-to-motion retrieval and retrieved spec-motion guided hand motion generation. 
In the frame-level spec-to-motion retrieval stage, we leverage mel-spectrogram representations that retain rich acoustic details. Meanwhile, frame-level contrastive learning is proposed to achieve temporal alignment between spectrogram and the motion embedding, which facilitates effective cross-modal retrieval.
Finally, in the retrieval spec-motion guided hand motion generation stage, we introduce a retrieval-guided motion generator that integrates the retrieval spec-motion feature to effectively guide motion synthesis and enhance generation quality.
To the best of our knowledge, we are the first to utilize RAG for the audio-to-motion task.

\subsection{Frame-level Spec-Motion Retrieval}
In this section, we introduce the Frame-level Spec–Motion Retrieval model (FSMR), which matches mel-spectrograms and motion sequences in a shared embedding space and retrieves the most relevant motion sequence for a given input. We adopt the mel-spectrogram as the acoustic representation for retrieval and as an auxiliary cue for subsequent motion generation. Compared with raw waveforms, mel-spectrograms provide a compact and perceptually structured audio representation \cite{zhou2024mel, tan2023motion}, capturing rich acoustic attributes such as rhythm, dynamics, and timbre \cite{kim2025memorytalker}. These acoustic cues complement waveform-level features and provide additional guidance for motion generation.

Our frame-level spec-to-motion Retrieval module comprises three key components: (1) a dual-encoder architecture with two different modality inputs (i.e., the mel-spectrogram and the motion sequences), (2) frame-level contrastive learning, and (3) a motion decoder. We describe each component in detail as follows.

\noindent \textbf{Dual Encoder.}
To achieve cross-modal retrieval between audio and motion modalities, we adopt a dual encoder architecture following the design of previous work \cite{petrovich2023tmr, radford2021learning, yu2024exploring}. 
Existing methods typically learn a Gaussian distribution and output its parameters ($\mu$ and $\sigma$), further utilizing the reparameterization trick to sample latent vector as a global representation.
However, these approaches assume a Gaussian distribution over the entire sequence, producing a global latent representation and discarding the fine-grained temporal dynamics that are crucial for temporally aligned audio-to-motion synthesis.
Unlike prior approaches that model global cross-modal embeddings via Gaussian distribution parameterization, our Transformer-based encoders~\cite{vaswani2017attention} directly learn frame-level representations, allowing the model to capture fine-grained temporal dependencies.

Specifically, the motion encoder processes raw motion sequences to extract frame-level motion embeddings $E(M)$, while the spectrogram encoder takes frame-level mel-spectrograms derived from audio waveforms as input. Each spectrogram is generated by converting each audio waveform into 128-dimensional log Mel filterbank (fbank) features of length $S$, using a 25ms Hann window with a 10ms stride. For a corresponding $N$-frame hand motion, we preprocess the spectrogram into $N$ temporally aligned frames. 
For each frame $i$, we first compute its center position in the spectrogram as $s_{center_i} = \lfloor i \cdot S/N \rfloor$. Then a fixed-length segment of size $s_{length}$ is extracted, which spans from $s_{start_i} = s_{center_i} - \lfloor s_{length}/2 \rfloor$ to $s_{end_i} = s_{start_i} + s_{length}$. Finally, mean pooling is applied over this segment to aggregate the local temporal context, yielding a motion-aligned spectrogram feature at the frame level. The resulting features of the hand motion–aligned spectrogram are subsequently encoded by the spectrogram encoder to produce frame-level spectrogram embeddings $E(S)$. 
These frame-level embeddings from the dual encoders are then used to calculate similarity scores in our Frame-level Contrastive Learning framework.

\noindent \textbf{Frame-level Contrastive Learning.} 
Contrastive learning has recently been applied in 3D motion retrieval \cite{petrovich2023tmr, yu2024exploring, yu2025remogpt, kalakonda2025morag} to optimize feature representations such that paired samples lie close and unpaired ones remain distant, allowing retrieval to be performed via similarity ranking.
However, the contrastive learning employed in these methods \cite{petrovich2023tmr, yu2024exploring} focuses on global semantic alignment between modalities, which limits its ability to capture fine-grained temporal correspondence.
To better model the temporal alignment between hand movements and mel-spectrogram, we propose frame-level contrastive learning. 

Specifically, given the $n$-th spectrogram embedding $E(S)^n$ and the
$m$-th motion embedding $E(M)^m$ from a batch of size $B$, where
$n,m \in \{1,\ldots,B\}$, each embedding is represented as an
$N \times D$ matrix. Here, $N$ denotes the number of frames and $D$
denotes the dimension of each frame embedding. We construct the
frame-level similarity matrix $FS^{n,m}$ by computing the pairwise cosine
similarities between their frame embeddings.
For the $n$-th spectrogram and the $m$-th motion embeddings, the similarity matrix is defined as
\begin{equation}
FS_{ij}^{n,m}
=
\cos\left(E(S)_i^n, E(M)_j^m\right),
\label{eq:frame_similarity}
\end{equation}
where $i,j\in\{1,\ldots,N\}$ denote the frame indices.

The frame-level similarity matrix is then aggregated into an
instance-level similarity matrix $IS$ through diagonal averaging:
\begin{equation}
IS_{nm}
=
\frac{1}{N}
\sum_{i=1}^{N} FS_{ii}^{n,m},
\label{eq:instance_similarity}
\end{equation}
where each element of $IS$ represents the average similarity between
temporally corresponding spectrogram and motion frames.

To effectively structure the embedding space, we apply contrastive
learning based on the instance-level similarity scores derived from
the frame-level similarities. We define $(E(S)^n,E(M)^m)$ as a positive
pair when $n=m$ and as a negative pair when $n\neq m$. Based on
InfoNCE~\cite{oord2018representation}, the contrastive loss is formulated as
\begin{equation}
\resizebox{0.9\columnwidth}{!}{$
\mathcal{L}_{\text{NCE}}
=
-\frac{1}{2B}
\sum_{n=1}^{B}
\left(
\log
\frac{\exp(IS_{nn}/\tau)}
{\sum_{m=1}^{B}\exp(IS_{nm}/\tau)}
+
\log
\frac{\exp(IS_{nn}/\tau)}
{\sum_{m=1}^{B}\exp(IS_{mn}/\tau)}
\right),
$}
\label{eq:nce}
\end{equation}
where $\tau$ is the temperature hyperparameter. This loss encourages the proposed frame-level spec-motion retrieval process to maximize instance-wise similarity for matched spectrogram-motion pairs while minimizing similarity for unmatched ones.

\noindent \textbf{Motion Decoder.} 
To encourage the embeddings from both modalities to preserve motion-relevant structural information, we employ a shared Transformer-based motion decoder \cite{vaswani2017attention} to reconstruct motion sequences from either modality. Specifically, the frame-level embeddings ($E \in R^{N \times D}$), extracted by either the spectrogram or motion encoder, are directly fed into the decoder to generate 3D piano hand motion sequences. Sinusoidal positional encodings are added to retain the temporal order of the frame-level representations, allowing the decoder to model dependencies and motion dynamics across frames.

\subsection{Retrieval Spec-Motion Guided Hand Motion Generation}

In this section, we present the second stage of our framework, Retrieval Spec–Motion Guided Hand Motion Generation. This stage generates realistic and plausible hand motions from audio inputs by incorporating retrieved motion and mel-spectrogram features from a spectrogram–motion database. These retrieved features provide temporal guidance, enabling the generator to produce more expressive motion sequences. This stage consists of two components: the Spectrogram-to-Spec–Motion Retrieval module and the Retrieval-Guided Motion Generator.

\noindent \textbf{Spectrogram to Spec-Motion Retrieval.} 
In the Spectrogram to Spec-Motion Retrieval, we construct a spectrogram–motion database by encoding all training samples with the pre-trained spectrogram and motion encoders from the frame-level Spec-Motion Retrieval stage and storing their frame-level embeddings. 

To obtain the retrieved spec–motion features, we compute the similarity between the input spectrogram embedding and the motion embeddings stored in the database within the shared embedding space, and retrieve the most relevant spec–motion features.
Specifically, we first convert the input audio into a mel-spectrogram and feed it into the pre-trained spectrogram encoder to obtain frame-level mel-spectrogram embeddings. We then compute frame-level similarities between the query mel-spectrogram embeddings and the motion embedding sequences stored in the retrieval database. These frame-level similarity scores are aggregated along the temporal diagonal to obtain an instance-level similarity score for each database entry, which serves as the final retrieval score. Based on these scores, we select the motion embedding sequence with the highest instance-level similarity and retrieve its corresponding index.
Using these indices, we obtain the mel-spectrogram embeddings paired with the retrieved motion sequence. 
We then combine the retrieved motion and mel-spectrogram embeddings to form the retrieved spec–motion feature ($F_r$), which provides temporal guidance for the subsequent motion generator.
Combining the retrieved motion and spectrogram features helps preserve their cross-modal correspondence by jointly providing complementary motion priors and acoustic context, as evidenced by the ablation results in Table~\ref{tab:ablation_architecture}.

\begin{table*}[t]
\centering
{\scriptsize
\setlength{\tabcolsep}{2pt}
\begin{tabular*}{\textwidth}{@{\extracolsep{\fill}}lcccccccccccc@{}}
\toprule
\multirow{2}{*}{\textbf{Method}}
& \multicolumn{5}{c}{\textbf{Left Hand}}
& \multicolumn{5}{c}{\textbf{Right Hand}}
& \multirow{2}{*}{\textbf{FID}$\downarrow$}
& \multirow{2}{*}{\textbf{Params (M)}$\downarrow$} \\
\cmidrule(lr){2-6}
\cmidrule(lr){7-11}
& \textbf{FGD}$\downarrow$
& \textbf{WGD}$\downarrow$
& \textbf{PD}$\downarrow$
& \textbf{Smooth}$\downarrow$
& \textbf{Beat}$\uparrow$
& \textbf{FGD}$\downarrow$
& \textbf{WGD}$\downarrow$
& \textbf{PD}$\downarrow$
& \textbf{Smooth}$\downarrow$
& \textbf{Beat}$\uparrow$
& & \\
\midrule
\multicolumn{13}{c}{\textbf{PianoMotion10M dataset}} \\

EmoTalk \cite{peng2023emotalk}
& 0.445 & 0.232 & 0.044 & 0.353 & 0.254
& 0.360 & 0.259 & 0.033 & 0.313 & 0.270
& 4.645 & 308 \\

LivelySpeaker \cite{zhi2023livelyspeaker}
& 0.538 & 0.220 & 0.038 & 0.406 & 0.258
& 0.535 & 0.249 & 0.030 & 0.334 & 0.263
& 4.157 & 321 \\

ReMoDiffuse \cite{zhang2023remodiffuse}
& 0.457 & 0.221 & 0.042 & 0.409 & 0.257
& 0.437 & 0.248 & 0.032 & 0.328 & 0.267
& 3.918 & 149 \\

PianoMotion10M \cite{gan2024pianomotion10m}
& 0.432 & 0.219 & 0.041 & 0.412 & 0.248
& 0.418 & 0.247 & 0.034 & 0.338 & 0.256
& 3.529 & 323 \\

S2C \cite{liu2025separate}
& 0.382 & 0.217 & 0.039 & 0.392 & 0.257
& 0.366 & 0.243 & 0.032 & 0.320 & 0.268
& 3.245 & 942 \\

\textbf{ReSpecMo (Ours)}
& \textbf{0.312} & \textbf{0.212}
& \textbf{0.034} & \textbf{0.351} & \textbf{0.289}
& \textbf{0.308} & \textbf{0.242}
& \textbf{0.028} & \textbf{0.286} & \textbf{0.304}
& \textbf{3.105} & \textbf{157} \\

\midrule
\multicolumn{13}{c}{\textbf{FürElise dataset}} \\

EmoTalk \cite{peng2023emotalk}
& 0.651 & 0.263 & 0.047 & 0.465 & 0.219
& 0.649 & 0.267 & 0.043 & 0.455 & 0.225
& 4.950 & 308 \\

LivelySpeaker \cite{zhi2023livelyspeaker}
& 0.626 & 0.265 & 0.050 & 0.550 & 0.198
& 0.624 & 0.268 & 0.049 & 0.513 & 0.199
& 4.269 & 321 \\

ReMoDiffuse \cite{zhang2023remodiffuse}
& 0.487 & 0.259 & 0.048 & 0.497 & 0.202
& 0.474 & 0.261 & 0.046 & 0.478 & 0.215
& 4.122 & 149 \\

PianoMotion10M \cite{gan2024pianomotion10m}
& 0.460 & 0.246 & 0.045 & 0.521 & 0.216
& 0.457 & 0.254 & 0.044 & 0.459 & 0.227
& 3.947 & 323 \\

S2C \cite{liu2025separate}
& 0.456 & 0.258 & 0.042 & 0.464 & 0.223
& 0.448 & 0.262 & 0.040 & 0.435 & 0.239
& 3.904 & 942 \\

\textbf{ReSpecMo (Ours)}
& \textbf{0.435} & \textbf{0.224}
& \textbf{0.039} & \textbf{0.368} & \textbf{0.246}
& \textbf{0.427} & \textbf{0.243}
& \textbf{0.032} & \textbf{0.302} & \textbf{0.258}
& \textbf{3.651} & \textbf{157} \\

\bottomrule
\end{tabular*}
}
\caption{Quantitative comparison on PianoMotion10M and
FürElise using HuBERT-Base and a Transformer decoder.
S2C denotes Separate to Collaborate.
$\downarrow$/$\uparrow$ indicates lower/higher is better.}
\label{tab:hand_motion_evaluation}
\end{table*}

\noindent \textbf{Retrieval Guided Motion Generator.} 
Retrieval Guided Motion Generator aims to incorporate retrieved spec–motion features into the generation process, allowing the model to leverage additional knowledge and improve motion synthesis. To support this, we introduce a frame-level retrieval strategy that leverages temporally aligned spectrogram–motion embeddings, ensuring that the retrieval spec-motion feature provide fine-grained temporal guidance to the generator.

Specifically, we first use an audio encoder \cite{hsu2021hubert, baevski2020wav2vec} to extract frame-level audio representations from the input audio. The Spectrogram to Spec-Motion Retrieval module then retrieves the most relevant spec-motion features $F_r$.
Within the Retrieval-Guided Motion Generator, we introduce a Retrieval Spec–Motion Guided Attention (RSM-Attn) module that integrates the audio representations with the retrieved spec–motion feature through cross-attention to guide hand motion generation. The detailed architecture is provided in the Supplementary Material.

Given an input audio waveform $x_a$, we extract high-level frame-level audio representations $F_a$. Following PianoMotion10M \cite{gan2024pianomotion10m}, we employ the same backbone networks \cite{baevski2020wav2vec, hsu2021hubert} and audio encoders \cite{vaswani2017attention} to obtain $F_a$. In parallel, the retrieval spec-motion feature $F_r$ is constructed through the Spectrogram to Spec-Motion Retrieval process. 
With $F_a$ and $F_r$ as inputs, the retrieval-guided motion generator synthesizes hand motions through a single forward pass. 
The motion generator adopts an encoder–decoder Transformer architecture comprising 8 stacked encoder layers and 8 stacked decoder layers, as shown in the Fig. \ref{fig:architecture}. 
Each encoder layer models temporal dependencies using self-attention over the concatenated audio and retrieval features, 
while each decoder layer incorporates Retrieval Spec-Motion Guided Attention (RSM-Attn) to construct motion representations conditioned on the final layers of encoder output.
The encoder processes the concatenated input $[F_a; F_r]$ and employs self-attention to fuse the audio and retrieved spec-motion features, producing the encoded representation $F_e$.
These encoded features are then used as queries in the subsequent decoder to guide motion generation. 
In the decoder, the proposed RSM-Attn operates as a standard cross-attention mechanism, 
where $F_r$ serves as the key and value, and $F_e$ serves as the query:
\begin{equation}
\operatorname{RSM\text{-}Attn}(\mathbf{F}_e,\mathbf{F}_r)
=
\operatorname{Softmax}
\left(
\frac{\mathbf{F}_e\mathbf{F}_r^{\top}}{\sqrt{d}}
\right)
\mathbf{F}_r
\label{eq:rsm_attn}
\end{equation}
Through this attention mechanism, the model adaptively integrates retrieved motion and mel-spectrogram embedding, guiding the motion generation process with retrieval spec-motion feature. 
Finally, two multilayer perceptron (MLP) layers are applied to the decoder output to reconstruct the hand motion sequence.

\begin{table*}[t]
\centering
{\scriptsize
\renewcommand{\arraystretch}{0.9}
\setlength{\aboverulesep}{0.3pt}
\setlength{\belowrulesep}{0.3pt}
\setlength{\tabcolsep}{1.5pt}
\begin{tabular*}{\textwidth}{@{\extracolsep{\fill}}l*{12}{c}@{}}
\toprule
\multirow{2}{*}{\textbf{Methods}}
& \multicolumn{6}{c}{\textbf{Spectrogram$\rightarrow$Motion}}
& \multicolumn{6}{c}{\textbf{Motion$\rightarrow$Spectrogram}} \\
\cmidrule(lr){2-7}\cmidrule(lr){8-13}
& R@1$\uparrow$ & R@2$\uparrow$ & R@3$\uparrow$
& R@5$\uparrow$ & R@10$\uparrow$ & MedR$\downarrow$
& R@1$\uparrow$ & R@2$\uparrow$ & R@3$\uparrow$
& R@5$\uparrow$ & R@10$\uparrow$ & MedR$\downarrow$ \\
\midrule
\multicolumn{13}{c}{\textbf{PianoMotion10M}} \\
TMR
& 16.74 & 28.79 & 35.71 & 45.09 & 65.85 & 6.00
& 15.62 & 26.79 & 34.82 & 46.88 & 65.85 & 6.00 \\
MotionPatches
& 23.50 & 38.94 & 49.15 & 60.20 & 75.80 & 4.00
& 22.10 & 36.45 & 47.30 & 58.75 & 74.95 & 5.00 \\
MoRAG
& 34.62 & 51.18 & 61.54 & 72.31 & 85.46 & 3.25
& 33.35 & 49.57 & 60.21 & 71.80 & 84.52 & 3.79 \\
\textbf{FSMR (Ours)}
& \textbf{54.02} & \textbf{71.65} & \textbf{80.58}
& \textbf{88.62} & \textbf{95.09} & \textbf{1.00}
& \textbf{52.68} & \textbf{70.08} & \textbf{78.34}
& \textbf{87.28} & \textbf{95.09} & \textbf{1.00} \\
\midrule
\multicolumn{13}{c}{\textbf{FürElise}} \\
MoRAG
& 26.67 & 26.67 & 33.33 & 73.33 & 93.33 & 5.00
& 13.32 & 26.67 & 46.66 & 66.66 & 93.33 & 4.00 \\
\textbf{FSMR (Ours)}
& \textbf{46.66} & \textbf{53.33} & \textbf{66.66}
& \textbf{86.66} & \textbf{100.00} & \textbf{2.00}
& \textbf{33.33} & \textbf{46.66} & \textbf{53.33}
& \textbf{93.33} & \textbf{100.00} & \textbf{3.00} \\
\bottomrule
\end{tabular*}
}
\caption{Retrieval performance comparison on the
PianoMotion10M and FürElise.
Higher R@K and lower MedR are better.}
\label{tab:retrieval-benchmark}
\vspace{-1.0em}
\end{table*}

\section{Experiment}

\begin{figure*}[t]
    \centering
    \includegraphics[width=0.85\linewidth]{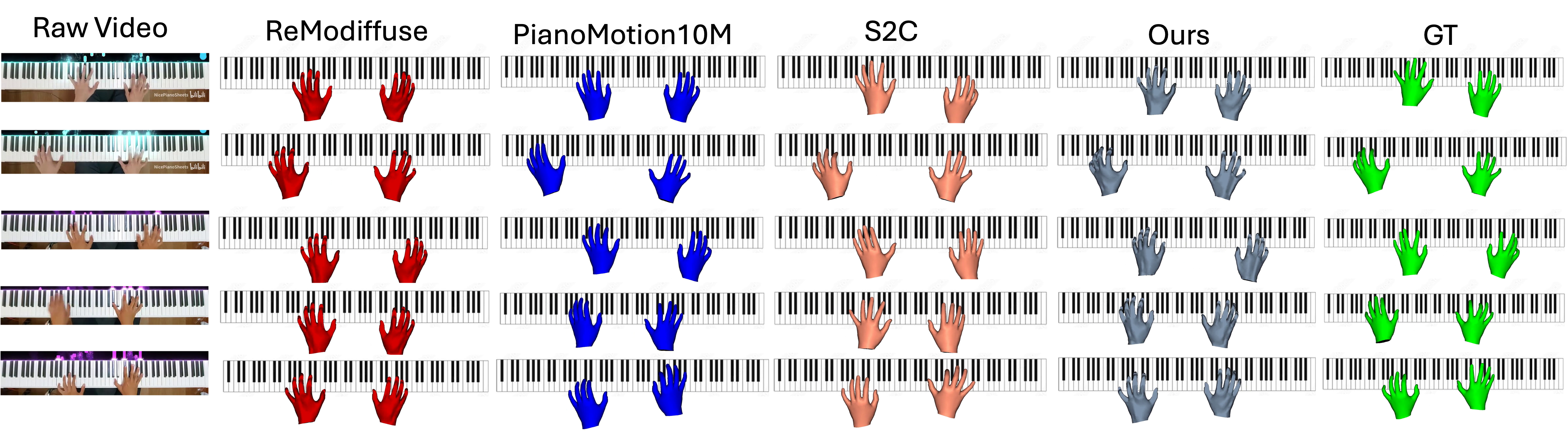}
    \caption{Qualitative results for audio-to-motion generation. We visualize generated hand gestures across frames for different methods. Our approach produces motions with higher visual fidelity. }
    \label{fig:Generation-sota}
    \vspace{-1.0em}
\end{figure*}

\begin{figure}[t]
    \centering
    \includegraphics[width=0.9\linewidth]{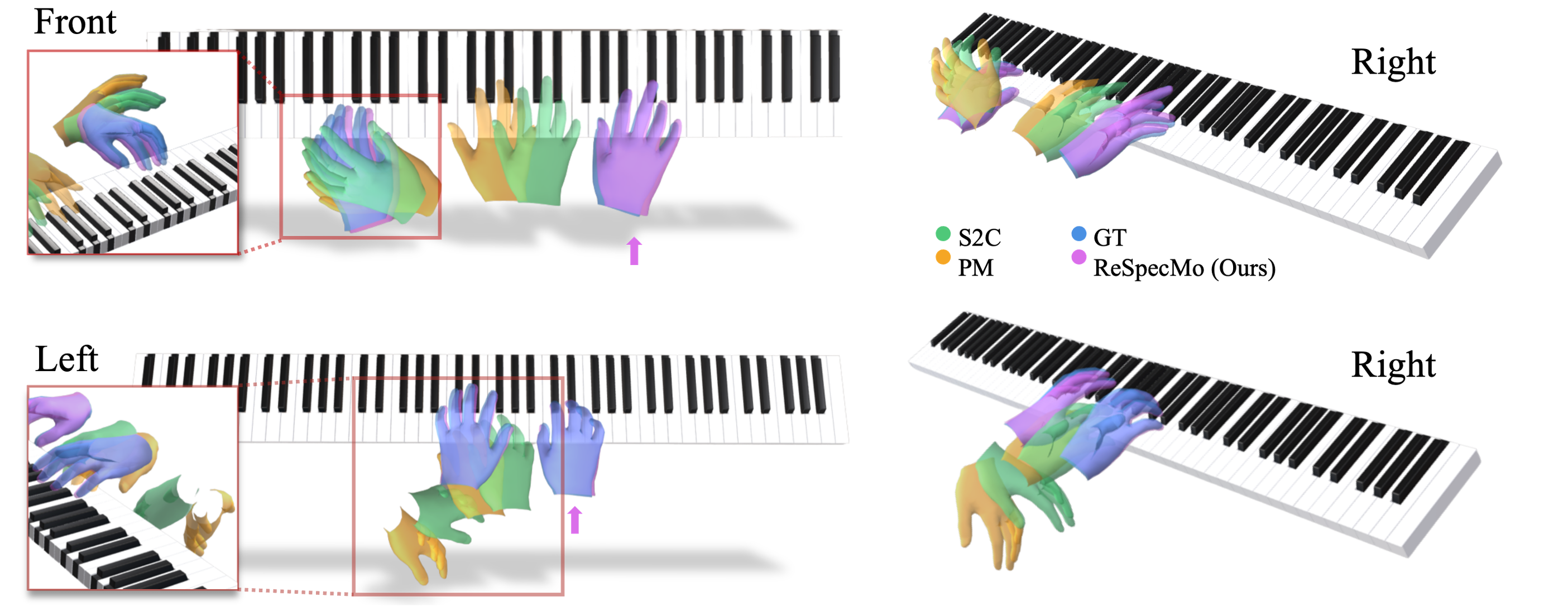}
    \caption{Qualitative results on FürElise dataset, comparing with PianoMotion10M in yellow, Separate to Collaborate in green and our ReSpecMo in purple. Blue denotes GT.}
    \label{fig:ForElise}
    \vspace{-1.0em}
\end{figure}

\subsection{Experiment Settings}
We conduct experiments on two piano performance datasets: PianoMotion10M~\cite{gan2024pianomotion10m} and FürElise~\cite{wang2024furelise}. PianoMotion10M is the largest piano hand motion dataset, comprising 1,966 piano performance recordings with a total duration of 116 hours and 10 million annotated 3D hand poses. The recordings are segmented into 16,739 independent 30-second clips. FürElise contains 153 piano performance pieces with approximately 10 hours of recordings, and we adopt an 8:1:1 split for training, validation, and testing. For retrieval evaluation, we report Recall@(k) and Median Rank (MedR), while generation performance is evaluated using FID, FGD, WGD, PD, Smoothness, and Beat Alignment. All experiments are implemented in PyTorch and run on a single NVIDIA A100 GPU. We use Adam with learning rates of ($1\times10^{-4}$) and ($2\times10^{-5}$) for the retrieval and generation stages, respectively. Detailed dataset descriptions, metric definitions, and implementation settings are provided in the Supplementary Material.

\begin{table}[t]
\centering
{\scriptsize
\setlength{\tabcolsep}{2pt}
\begin{tabular*}{\columnwidth}{@{\extracolsep{\fill}}lcccccc@{}}
\toprule
\textbf{Methods} & R@1$\uparrow$ & R@2$\uparrow$ 
& R@3$\uparrow$ & R@5$\uparrow$ & R@10$\uparrow$ 
& MedR$\downarrow$ \\
\midrule
\multicolumn{7}{c}{\textbf{Spectrogram$\rightarrow$Motion retrieval}} \\
(a) w/o CL & 33.26 & 51.56 & 63.39 & 73.66 & 85.94 & 2.00 \\
(b) w SA & 41.36 & 59.14 & 70.08 & 81.27 & 92.54 & 1.70 \\
(c) \textbf{FSMR} & \textbf{54.02} & \textbf{71.65} & \textbf{80.58} & \textbf{88.62} & \textbf{95.09} & \textbf{1.00} \\
\midrule
\multicolumn{7}{c}{\textbf{Motion$\rightarrow$Spectrogram retrieval}} \\
(a) w/o CL & 33.93 & 48.88 & 60.94 & 70.31 & 85.71 & 3.00 \\
(b) w SA & 42.86 & 60.95 & 71.43 & 82.14 & 92.86 & 2.00 \\
(c) \textbf{FSMR} & \textbf{52.68} & \textbf{70.08} & \textbf{78.34} & \textbf{87.28} & \textbf{95.09} & \textbf{1.00} \\
\bottomrule
\end{tabular*}
}
\caption{Retrieval ablation on the PianoMotion10M validation set.
CL: contrastive learning loss; SA: semantic alignment
between spectrogram and motion.}
\label{tab:retrieval}
    \vspace{-1.0em}
\end{table}

\begin{table}[t]
\centering
{\scriptsize
\setlength{\tabcolsep}{1.5pt}
\begin{tabular*}{\columnwidth}{@{\extracolsep{\fill}}cccccc@{}}
\toprule
& R-Spectrogram
& R-Motion
& FID$\downarrow$
& FGD-L$\downarrow$
& FGD-R$\downarrow$\\
\midrule
(a) & --         & --         & 3.405 & 0.353 & 0.349 \\
(b) & --         & \checkmark & 3.312 & 0.342 & 0.340 \\
(c) & \checkmark & --         & 3.243 & 0.338 & 0.332 \\
(d) & \checkmark & \checkmark & \textbf{3.105} & \textbf{0.312} & \textbf{0.308} \\
\bottomrule
\end{tabular*}
}
\caption{Ablation of retrieved features on PianoMotion10M 
using HuBERT-Base. R-Spectrogram and R-Motion denote 
retrieved spectrogram and motion features. FGD-L/R 
denotes left/right-hand FGD.}
\label{tab:ablation_architecture}
\vspace{-1.0em}
\end{table}

\subsection{Experimental Results}
\noindent \textbf{Quantitative results.} 
For the \textit{retrieval} stage, we evaluate our model on both PianoMotion10M~\cite{gan2024pianomotion10m} and FürElise~\cite{wang2024furelise} under the standard retrieval metrics, with the results reported in Table~\ref{tab:retrieval-benchmark}.
Since no prior work directly addresses the spectrogram-to-motion retrieval problem, we adapt the architectures of MoRAG~\cite{kalakonda2025morag}, TMR~\cite{petrovich2023tmr} and MotionPatches~\cite{yu2024exploring} for a fair comparison.
All three baselines were originally designed for text-to-motion retrieval and operate on global representations, making them less effective in modeling the frame-level temporal correspondence between spectrograms and motion sequences.
As shown in Table~\ref{tab:retrieval-benchmark}, our proposed FSMR consistently achieves superior performance across all recall metrics and retrieval directions on both datasets, establishing a strong new benchmark for future spectrogram-to-motion retrieval research.

For the \textit{generation} stage, we quantitatively compare ReSpecMo with existing methods on the PianoMotion10M and FürElise datasets, as reported in Table~\ref{tab:hand_motion_evaluation}. To evaluate retrieval-augmented generation for piano hand motion synthesis, we further adapt and re-train ReMoDiffuse~\cite{zhang2023remodiffuse} for the audio-to-hand motion task.
ReSpecMo achieves better results across FGD, WGD, PD, Smoothness, and Beat Alignment, indicating improved motion quality and audio--motion synchronization. It also achieves better generation performance with substantially fewer parameters, requiring only 157M parameters compared with 323M for PianoMotion10M and 942M for S2C. These results demonstrate a favorable balance between generation quality and model efficiency.
In particular, ReSpecMo achieves better Beat Alignment than PianoMotion10M~\cite{gan2024pianomotion10m} and S2C~\cite{liu2025separate}, showing that the generated hand motions better follow the rhythmic structure of the input audio.
Compared with ReMoDiffuse~\cite{zhang2023remodiffuse}, which retrieves paired motion references based on CLIP-based text-to-text similarity and motion-length compatibility, ReSpecMo directly models frame-level correspondence between spectrogram and motion embeddings, achieving better generalization performance.

\noindent \textbf{Qualitative results.} 
For the \textit{retrieval} stage, we present qualitative results for both spectrogram-to-motion and motion-to-spectrogram retrieval, comparing FSMR with other approaches~\cite{kalakonda2025morag, petrovich2023tmr, yu2024exploring}. Additional visualizations are provided in the Supplemental Material.

For the \textit{generation} stage, we present qualitative comparisons with prior approaches~\cite{zhang2023remodiffuse, gan2024pianomotion10m, liu2025separate}. 
As shown in Fig.~\ref{fig:Generation-sota} and Fig.~\ref{fig:ForElise}, ReSpecMo generates hand motions that more closely match the ground truth in both position and pose. In contrast, competing methods exhibit larger spatial deviations and unnatural hand motions. The enlarged regions and corresponding 3D views further highlight these improvements in Fig.~\ref{fig:ForElise}. More visualizations are provided in the Supplemental Material.

\subsection{Ablation Study}

\noindent \textbf{Ablation on retrieval stage.} To evaluate the contribution of each component in the proposed retrieval stage, we conduct three ablation experiments, as shown in Table~\ref{tab:retrieval}:  
(a) \textit{w/o CL}, which removes frame-level contrastive learning between spectrogram and motion;
(b) \textit{w SA}, which performs semantic alignment between motion and spectrogram by pooling the temporal dimension to obtain global-level embeddings;   
(c) \textit{Frame-level Spec--Motion Retrieval} (FSMR), which corresponds to our full model.


As shown in Table~\ref{tab:retrieval}, 
Experiment (a) highlights the importance of frame-level contrastive learning, which establishes cross-modal frame-level alignment between spectrogram and motion representations.
Experiment (b) demonstrates that fine-grained temporal correspondence is more effective than coarse semantic alignment for spectrogram–motion retrieval.
In contrast, the full model in (c), FSMR, achieves the best performance, providing a strong baseline for cross-modal retrieval between spectrogram and motion.
The supplementary material further compares the instance- and frame-level similarity matrices of SA and FSMR, highlighting FSMR's stronger temporal alignment.

\noindent \textbf{Ablation on the generation stage.}
To investigate the contribution of the retrieved features in the proposed generation stage, we conduct four ablation settings, as reported in Table~\ref{tab:ablation_architecture}:
(a) the baseline model without retrieved features;
(b) a variant using only the retrieved motion features;
(c) a variant using only the retrieved spectrogram features; and
(d) the full model incorporating both retrieved spectrogram and motion features.

The baseline model in setting (a) produces the highest FID, FGD-L, and FGD-R scores, indicating that generation without retrieval guidance results in lower motion quality.
Introducing either retrieved motion features in setting (b) or retrieved spectrogram features in setting (c) consistently improves all three metrics, demonstrating that both modalities provide useful guidance for piano hand motion generation. Combining both types of retrieved features in setting (d) further improves the performance, achieving the lowest FID, FGD-L, and FGD-R scores. These results demonstrate the complementary roles of the retrieved spectrogram and motion features in generating realistic piano hand motions.

\subsection{Analysis on uncommon data}
\label{sec:uncommon}

\begin{figure}[t]
    \centering
    \includegraphics[width=0.75\linewidth]{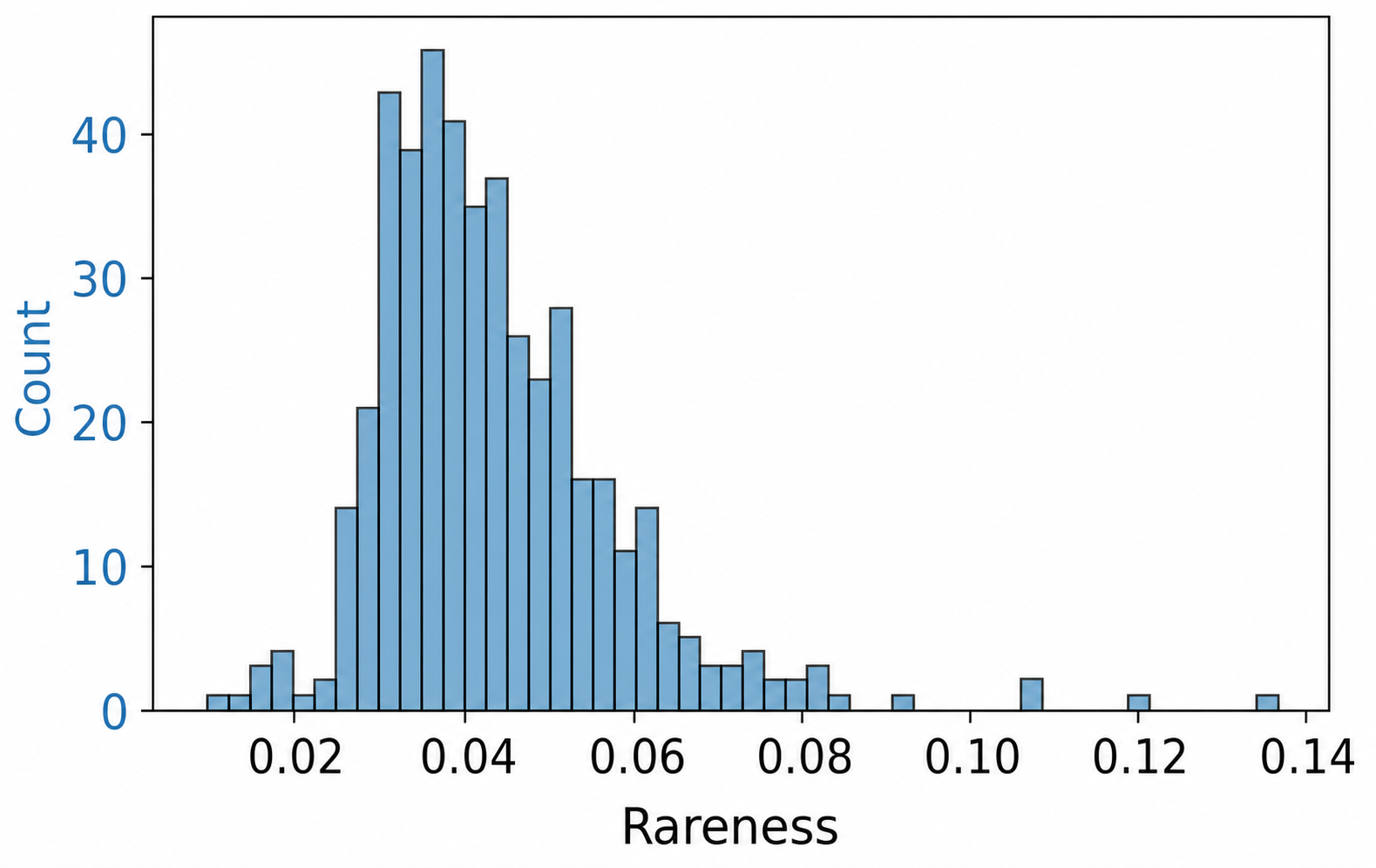}
     \caption{Rareness distribution of the valid set. We split all valid cases into 100 bins according to its Rareness value.}
    \label{fig:Rareness}
    \vspace{-1.0em}
\end{figure}

\begin{table}[t]
\centering
{\scriptsize
\setlength{\tabcolsep}{2pt}
\begin{tabular*}{\columnwidth}{@{\extracolsep{\fill}}l|ccc@{}}
\toprule
\textbf{Method} 
& \textbf{FID$\downarrow$} 
& \textbf{Tail 5\% FID$\downarrow$} 
& \textbf{Balanced FID$\downarrow$} \\
\midrule
PianoMotion10M \cite{gan2024pianomotion10m}
& 3.529 & 32.27 & 23.87 \\
Separate to Collaborate \cite{liu2025separate}
& 3.245 & 34.21 & 22.65 \\
\textbf{Ours} 
& \textbf{3.105} & \textbf{29.86} & \textbf{19.43} \\
\bottomrule
\end{tabular*}
}
\caption{Generalization evaluation on the PianoMotion 
validation set using HuBERT-Base. Best results are in bold.}
\label{tab:generalization} 
    \vspace{-1.0em}
\end{table}

To evaluate generalization fairly, we follow ReMoDiffuse~\cite{zhang2023remodiffuse} and adopt two FID variants based on sample rareness: Tail 5\% FID and Balanced FID. The rareness distribution of the validation set is shown in Fig.~\ref{fig:Rareness}.

We sort all samples in ascending order according to their rareness scores. Tail 5\% FID is computed over the subset containing the 5\% most rare samples, measuring the distributional discrepancy between their generated and ground-truth motions. For Balanced FID, we uniformly divide the rareness range into 100 bins and compute the FID within each non-empty bin. The final Balanced FID is obtained by averaging the FID scores across all bins, thereby reducing the dominance of frequently occurring samples.

As shown in Table~\ref{tab:generalization}, our method achieves the best results across all generalization metrics, substantially reducing both Tail 5\% FID and Balanced FID compared with previous approaches. These results indicate that ReSpecMo remains robust on rare and challenging samples and generalizes better to acoustically uncommon inputs. Further details, including the rareness computation and complete quantitative results, are provided in the Supplementary Material.

\section{Conclusion}
We present \textbf{ReSpecMo}, a retrieval-augmented 
audio-to-motion framework designed to improve 
generalization to rare audio inputs. By integrating 
Frame-level Spec--Motion Retrieval with Retrieval 
Spec--Motion Guided Generation, ReSpecMo leverages 
temporally aligned spectrogram--motion features to 
improve piano hand motion generation. Extensive 
experiments demonstrate its superiority in retrieval 
accuracy, generation quality, and generalization.

\small
\bibliography{aaai2027}



\clearpage

\appendix
This supplementary material provides additional details, experimental results, and visualizations to complement the main paper.

\section{Additional Method Details}
\subsection{RSM-Attn Architecture}

\begin{figure}[tp]
    \centering
    \includegraphics[width=0.7\linewidth]{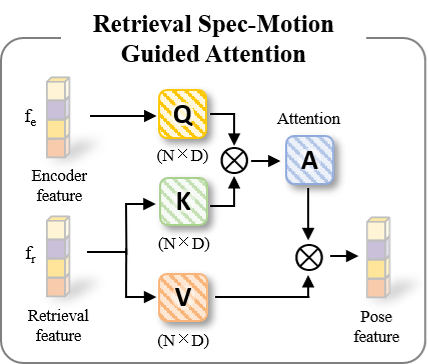}
    \caption{Overview of the proposed Retrieval Spec-Motion Guided Attention (RSM-Attn).}
    \label{fig:RSM-Attn}
\end{figure}

Fig. \ref{fig:RSM-Attn} demonstrates the architecture of Retrieval Spec-Motion Guided Attention (RSM-Attn).


\subsection{Training Objectives}
In this section, we introduce the two-stage training objectives for Frame-level Spec--Motion Retrieval and Retrieval Spec-Motion Guided Hand Motion Generation.

\noindent \textbf{Frame-level Spec-Motion Retrieval.} During cross-modal training, we sample batches of spectrogram-motion pairs at each iteration. The architecture consists of two independent encoders for inputting motion and audio, as well as a decoder that outputs hand motion. In the following, we introduce loss functions employed for model training.

Given a ground-truth pair of hand motion sequences $H_{1:N}$ and their corresponding spectrograms $Spec_{1:N}$, we employ three key learning objectives: (i) dual reconstruction losses for each modality pathway, (ii) a cross-modal embedding similarity loss to align the two modalities, and (iii) contrastive learning to enhance temporal alignment across two modalities. 
Overall, the motion decoder is trained using dual reconstruction losses, which are specifically designed to accommodate its two different modality inputs, i.e., the mel-spectrogram and motion embeddings. In contrast, the motion encoder is trained with a cross-modal embedding similarity loss together with a contrastive learning objective to facilitate alignment between the two modalities.

For dual reconstruction ($\mathcal{L}R$), we generate motion sequences $\hat{H}_{1:N}^M$ and $\hat{H}_{1:N}^{Spec}$ by feeding motion embeddings and spectrogram embeddings through the shared decoder. These reconstructions are evaluated against the ground-truth hand motion $H_{1:N}$ using:


\begin{equation}
\mathcal{L}_R
=
L_1\left(H_{1:N},\hat{H}_{1:N}^{M}\right)
+
L_1\left(H_{1:N},\hat{H}_{1:N}^{Spec}\right),
\label{eq:reconstruction_loss}
\end{equation}
where $L_1$ denotes the L1 loss.

For cross-modal embedding similarity loss ($\mathcal{L}_E$), we constrain the spectrogram and motion embedding to be as close as possible to each other, with the following loss term:
\begin{equation}
\mathcal{L}_E
=
L_1\left(E(S)_{1:N},E(M)_{1:N}\right).
\label{eq:embedding_loss}
\end{equation}

The total loss for training the FSMR module is
\begin{equation}
\mathcal{L}_{\mathrm{FSMR}}
=
\mathcal{L}_R
+
\lambda_E\mathcal{L}_E
+
\lambda_{\mathrm{NCE}}\mathcal{L}_{\mathrm{NCE}},
\label{eq:fsmr_total_loss}
\end{equation}
where $\mathcal{L}_{\mathrm{NCE}}$ is the contrastive loss defined in Eq.~\eqref{eq:nce}, and $\lambda_E$ and $\lambda_{\mathrm{NCE}}$ balance the corresponding loss terms.

\noindent \textbf{Retrieval Spec-Motion Guided Hand Motion Generation.} During generation training, we use position loss $\mathcal{L}_{p}$ and velocity loss $\mathcal{L}_{v}$ \cite{gan2024pianomotion10m}. The position loss $\mathcal{L}_{p}$ measures the $\ell_{1}$ distance between the predicted positions $\hat{H}_{1:N}$ and the ground-truth positions ${H}_{1:N}$, formulated as, where $N$ denotes $N$-th frame in a hand motion sequence:
\begin{equation}
\mathcal{L}_{P}
=
L_1\left(H_{1:N}, \hat{H}_{1:N}\right).
\label{eq:position_loss}
\end{equation}
 Furthermore, we adopt a velocity loss $\mathcal{L}_{v}$ to promote temporal smoothness and stability in the generated hand motions. It is defined as the $\ell_{1}$ distance between the predicted and ground-truth frame-to-frame velocity differences:
\begin{equation}
\mathcal{L}_{V}
=
L_1\left(
(\hat{H}_{N}-\hat{H}_{N-1})
-
(H_{N}-H_{N-1})
\right).
\label{eq:velocity_loss}
\end{equation}
where $L_1$ denotes the L1 loss.
Therefore, the total loss we use to train in the generation stage is the weighted sum: 
\begin{equation}
\mathcal{L}
=
\lambda_P \mathcal{L}_P
+
\lambda_V \mathcal{L}_V.
\label{eq:generation_loss}
\end{equation}
where $\lambda$ controls the importance of the corresponding loss.

\section{Experimental Setup}
\subsection{Datasets}
We conduct experiments on two piano hand-motion datasets: PianoMotion10M~\cite{gan2024pianomotion10m} and FürElise. PianoMotion10M is currently the largest publicly available piano motion dataset, comprising 1,966 piano performance audios with a total duration of 116 hours, synchronized MIDI files, and approximately 10 million hand-pose annotations. The dataset contains 16,739 30-second clips, including 7,519 training clips, 821 validation clips, and 8,399 test clips. Following previous methods~\cite{gan2024pianomotion10m,liu2025separate}, we evaluate piano hand-motion generation on the PianoMotion10M validation set.

To further assess the generalization capability of our method, we additionally conduct experiments on the FürElise dataset. FürElise is considerably smaller than PianoMotion10M, containing 153 audio pieces with a total duration of approximately 10 hours. Since its original evaluation protocol is not publicly available, we divide the released data into training, validation, and test sets using an 8:1:1 ratio. As existing baseline methods do not report results on the FürElise dataset, we re-implement the publicly available algorithms on FürElise under the same data split and experimental protocol.

\subsection{Implementation Details}
Following PianoMotion10M \cite{gan2024pianomotion10m}, we normalize all input sequences to 30 FPS via interpolation, with each music clip lasting 8 seconds. The proposed model is implemented in PyTorch.
For the retrieval stage, we train the network using the Adam optimizer with a learning rate of $1\times10^{-4}$ for 200 epochs. The overall objective combines three loss terms with weights $\lambda_{\text{R}}=1.0$, $\lambda_{\text{E}}=1.0\times10^{-5}$, and $\lambda_{\text{NCE}}=1.0$, where the contrastive loss is scaled by a temperature parameter $\tau=0.7$.
For the generation stage, the model is optimized with Adam at a learning rate of $2\times10^{-5}$ for 100,000 iterations. All experiments are conducted on a single NVIDIA A100 GPU.

\subsection{Evaluation Metrics}
For the retrieval task evaluation, Recall@k measures the proportion of queries whose correct matches appear within the top-$k$ retrieved results (higher is better). Following \cite{petrovich2023tmr}, we also report the Median Rank (MedR), which indicates the median position of the correct retrieval (lower is better). All retrieval metrics are computed on a gallery of unseen real motions (i.e., the validation set).

For the motion generation task, we follow PianoMotion10M \cite{gan2024pianomotion10m} to evaluate generated motion. Frechet Inception Distance (FID) measures the similarity between predicted gestures and real data in the latent space by computing the Frechet distance between their latent feature vectors. This metric evaluates the distributional difference between generated results and real data. Frechet Gesture Distance (FGD) is
used to measure the difference between the predicted gestures and ground truth in the MANO \cite{romero2022embodied} parameter space for a single hand. This metric helps evaluate the similarity of single-hand gestures. Wasserstein Gesture Distance (WGD) \cite{rubner2000earth}
quantifies the difference between two gesture distributions by computing the minimum “cost” required for optimal transport between probability distributions. Each
distribution is modeled using a Gaussian Mixture Model
(GMM) \cite{kolouri2018sliced} to accurately capture the complex characteristics of gestures. Position Distance (PD) measures the discrepancy
between predicted and ground-truth hand positions using the L2 (Euclidean) distance. This metric directly reflects the spatial accuracy of the generated hand trajectories, indicating how closely the predicted positions align with those of real performance gestures. Smoothness is measured by calculating the acceleration of each joint. However, static hand positions exhibit the highest smoothness, which contradicts the desired outcome. To address this, we use the ground truth
acceleration as a reference and employ relative acceleration as the smoothness metric. Furthermore, to evaluate the beat alignment between two modality, we additionally report beat alignment following \cite{siyao2022bailando}, where higher is better.

\section{Additional Experimental Results}
\subsection{Full Quantitative Results}
\begin{table*}[htbp]
\centering
\renewcommand{\arraystretch}{1.12}

\resizebox{\textwidth}{!}{%
\begin{tabular}{ll|c|c|c|c|c|c|c|c|c|c|c|c|c}
\hline
\multirow{2}{*}{\textbf{Method}}
& \multirow{2}{*}{}
& \multirow{2}{*}{\textbf{Decoder}}
& \multicolumn{5}{c|}{\textbf{Left Hand}}
& \multicolumn{5}{c|}{\textbf{Right Hand}}
& \multirow{2}{*}{\textbf{FID$\downarrow$}}
& \multirow{2}{*}{\textbf{Params (M)$\downarrow$}}
\\
\cline{4-13}
&
&
&
\textbf{FGD$\downarrow$}
& \textbf{WGD$\downarrow$}
& \textbf{PD$\downarrow$}
& \textbf{Smooth$\downarrow$}
& \textbf{Beat$\uparrow$}
& \textbf{FGD$\downarrow$}
& \textbf{WGD$\downarrow$}
& \textbf{PD$\downarrow$}
& \textbf{Smooth$\downarrow$}
& \textbf{Beat$\uparrow$}
&
&
\\
\hline

\multicolumn{2}{c|}{EmoTalk (2023) \cite{peng2023emotalk}}
& TF
& 0.445 & 0.232 & 0.044 & 0.353 & 0.254
& 0.360 & 0.259 & 0.033 & 0.313 & 0.270
& 4.645 & 308
\\
\hline

\multicolumn{2}{c|}{LivelySpeaker (2023) \cite{zhi2023livelyspeaker}}
& TF
& 0.538 & 0.220 & 0.038 & 0.406 & 0.258
& 0.535 & 0.249 & 0.030 & 0.334 & 0.263
& 4.157 & 321
\\
\midrule

\multirow{3}{*}{Wav2vec-Base}
& PianoMotion10M (2025) \cite{gan2024pianomotion10m}
& TF
& 0.426 & 0.219 & 0.040 & 0.402 & 0.245
& 0.424 & 0.246 & 0.033 & 0.334 & 0.255
& 3.608 & 323
\\
\cline{2-15}

& Separate to Collaborate (2025) \cite{liu2025separate}
& TF
& 0.364 & 0.217 & 0.038 & 0.392 & 0.251
& 0.352 & 0.245 & 0.031 & 0.322 & 0.263
& 3.332 & 942
\\
\cline{2-15}

& Ours
& TF
& \textbf{0.314} & \textbf{0.213} & \textbf{0.034}
& \textbf{0.353} & \textbf{0.290}
& \textbf{0.310} & \textbf{0.242} & \textbf{0.028}
& \textbf{0.288} & \textbf{0.302}
& \textbf{3.112} & \textbf{157}
\\
\midrule

\multirow{3}{*}{HuBERT-Base}
& ReMoDiffuse (2023) \cite{zhang2023remodiffuse}
& TF
& 0.457 & 0.221 & 0.042 & 0.409 & 0.257
& 0.437 & 0.248 & 0.032 & 0.328 & 0.267
& 3.918 & 149
\\
\cline{2-15}

& PianoMotion10M (2025) \cite{gan2024pianomotion10m}
& TF
& 0.432 & 0.219 & 0.041 & 0.412 & 0.248
& 0.418 & 0.247 & 0.034 & 0.338 & 0.256
& 3.529 & 323
\\
\cline{2-15}

& Separate to Collaborate (2025) \cite{liu2025separate}
& TF
& 0.382 & 0.217 & 0.039 & 0.392 & 0.257
& 0.366 & 0.243 & 0.032 & 0.320 & 0.268
& 3.245 & 942
\\
\cline{2-15}

& Ours
& TF
& \textbf{0.312} & \textbf{0.212} & \textbf{0.034}
& \textbf{0.351} & \textbf{0.289}
& \textbf{0.308} & \textbf{0.242} & \textbf{0.028}
& \textbf{0.286} & \textbf{0.304}
& \textbf{3.105} & \textbf{157}
\\
\midrule

\multirow{3}{*}{Wav2vec-Large}
& PianoMotion10M (2025) \cite{gan2024pianomotion10m}
& TF
& 0.372 & 0.214 & 0.038 & 0.251 & 0.253
& 0.354 & 0.244 & 0.030 & 0.209 & 0.252
& 3.376 & 557
\\
\cline{2-15}

& Separate to Collaborate (2025) \cite{liu2025separate}
& TF
& 0.324 & 0.213 & 0.036 & 0.238 & 0.260
& 0.315 & 0.241 & 0.028 & 0.204 & 0.276
& 3.145 & 1447
\\
\cline{2-15}

& Ours
& TF
& \textbf{0.284} & \textbf{0.213} & \textbf{0.032}
& \textbf{0.218} & \textbf{0.319}
& \textbf{0.282} & \textbf{0.241} & \textbf{0.027}
& \textbf{0.193} & \textbf{0.323}
& \textbf{2.998} & \textbf{378}
\\
\midrule

\multirow{4}{*}{HuBERT-Large}
& ReMoDiffuse (2023) \cite{zhang2023remodiffuse}
& TF
& 0.410 & 0.226 & 0.043 & 0.358 & 0.242
& 0.425 & 0.254 & 0.036 & 0.347 & 0.249
& 3.559 & 315
\\
\cline{2-15}

& PianoMotion10M (2025) \cite{gan2024pianomotion10m}
& TF
& 0.372 & 0.217 & 0.037 & 0.248 & 0.253
& 0.351 & 0.244 & 0.030 & 0.205 & 0.251
& 3.281 & 557
\\
\cline{2-15}

& Separate to Collaborate (2025) \cite{liu2025separate}
& TF
& 0.309 & 0.215 & 0.035 & 0.229 & 0.258
& 0.293 & 0.242 & 0.028 & 0.198 & 0.272
& 3.012 & 1447
\\
\cline{2-15}

& Ours
& TF
& \textbf{0.281} & \textbf{0.212} & \textbf{0.031}
& \textbf{0.215} & \textbf{0.324}
& \textbf{0.278} & \textbf{0.240} & \textbf{0.027}
& \textbf{0.190} & \textbf{0.327}
& \textbf{2.985} & \textbf{378}
\\
\bottomrule
\end{tabular}%
}
\caption{Quantitative evaluation of our proposed hand motion
generation baseline and existing models on the validation set.
We present a comparative analysis of various network architectures,
highlighting the performance and efficiency of our baseline in
generating hand motion.}
\label{tab:hand_motion_evaluation_full}
\end{table*}


For the \textit{generation} stage, we conduct a comprehensive quantitative comparison on the PianoMotion10M dataset across four audio backbones, namely Wav2vec-Base, HuBERT-Base, Wav2vec-Large, and HuBERT-Large, as reported in Table~\ref{tab:hand_motion_evaluation_full}. Separate to Collaborate (S2C)~\cite{liu2025separate} was originally trained and evaluated only with the HuBERT-Large backbone. To enable a fair comparison under matched backbone settings, we re-train S2C using its officially released implementation with Wav2vec-Base, HuBERT-Base, and Wav2vec-Large, following the backbone configurations adopted in PianoMotion10M~\cite{gan2024pianomotion10m}. We also adapt and re-train ReMoDiffuse~\cite{zhang2023remodiffuse} for the audio-to-hand motion generation task to further assess the effectiveness of retrieval-augmented generation.

Across the four audio backbones, ReSpecMo consistently achieves strong performance in terms of FGD, WGD, PD, Smoothness, and Beat alignment. The lower distributional and temporal errors indicate that our method generates hand motions with improved fidelity, global consistency, and temporal smoothness, while its stronger Beat alignment demonstrates more effective synchronization with the input audio. The consistent improvements across both base and large audio encoders further show that the proposed framework is robust to the choice of acoustic representation and can generalize across different backbone configurations.

ReSpecMo also provides a favorable balance between generation quality and model efficiency. It requires only 157M parameters when equipped with the base backbones and 378M parameters with the large backbones, compared with 323M and 557M for PianoMotion10M, and 942M and 1,447M for S2C, respectively. Thus, under each matched backbone setting, ReSpecMo achieves competitive or superior generation performance with substantially fewer parameters.

Compared with the retrieval-augmented baseline ReMoDiffuse~\cite{zhang2023remodiffuse}, ReSpecMo achieves better generation performance, demonstrating the effectiveness of the proposed frame-level spectrogram--motion retrieval mechanism and contrastive alignment strategy.

\subsection{Model Complexity}
\begin{table}[t]
    \centering
    \resizebox{0.55\columnwidth}{!}{
    \begin{tabular}{c|cc}
        \toprule
        Method
        & Params (M) $\downarrow$
        & FLOPs (G) $\downarrow$ \\
        \midrule
        PianoMotion10M & 557  & 87  \\
        S2C            & 1447 & 227 \\
        Ours           & \textbf{378} & \textbf{59} \\
        \bottomrule
    \end{tabular}
    }
    \caption{Comparison of model parameters and computational complexity. Lower values indicate better efficiency.}
    \label{tab:model-complexity}
\end{table}

We further compare the model size and computational complexity of different generation methods under the HuBERT-Large backbone setting, as reported in Table~\ref{tab:model-complexity}. ReSpecMo contains 378M parameters and requires 59G FLOPs, which are substantially lower than the 557M parameters and 87G FLOPs required by PianoMotion10M, as well as the 1,447M parameters and 227G FLOPs required by S2C. Specifically, ReSpecMo reduces the parameter count by approximately 32.1\% and the computational cost by approximately 32.2\% compared with PianoMotion10M. Compared with S2C, it reduces the parameter count by approximately 73.9\% and the FLOPs by approximately 74.0\%. These results demonstrate the computational efficiency of ReSpecMo compared with existing generation methods.

\subsection{Additional Ablation Studies}
\subsubsection{Number of Retrieved Samples}

\begin{table}[t]
    \centering
    \resizebox{0.9\columnwidth}{!}{%
    \begin{tabular}{@{}lcccc@{}}
        \toprule
        \textbf{Setting}
        & \textbf{\# Retrieved Samples}
        & \textbf{FID} $\downarrow$
        & \textbf{FGD-L} $\downarrow$
        & \textbf{FGD-R} $\downarrow$ \\
        \midrule
        (a) & 1 & \textbf{2.985} & \textbf{0.281} & \textbf{0.278} \\
        (b) & 2 & 3.184          & 0.310 & 0.298 \\
        (c) & 3 & 3.215          & 0.317 & 0.302 \\
        \bottomrule
    \end{tabular}
    }
    \caption{
        Ablation study on the number of retrieved samples.
        All settings use the HuBERT-Large audio backbone together with both
        retrieved spectrogram and motion features.
        Results are reported on the PianoMotion10M validation set with HuBERT-Large audio encoder.
    }
    \label{tab:supp_architecture}
\end{table}


To examine whether using more retrieved samples can provide richer guidance for the generation stage, we conduct an ablation study using one, two, and three retrieved samples, as reported in Table~\ref{tab:supp_architecture}. Setting (a) corresponds to the full ReSpecMo model using a single retrieved sample, while settings (b) and (c) use two and three retrieved samples, respectively. For the multi-sample settings, the retrieved spectrogram and motion features are averaged before being incorporated into the generation stage.

As shown in Table~\ref{tab:supp_architecture}, using a single retrieved sample achieves the best performance, with an FID of 2.985, an FGD-L of 0.281, and an FGD-R of 0.278. Increasing the number of retrieved samples to two or three consistently degrades performance across all three metrics. In particular, the FID increases to 3.184 and 3.215, respectively, while the corresponding FGD scores also increase. These results indicate that simply aggregating more retrieved samples does not provide additional benefits. Instead, averaging multiple retrieved samples may introduce redundant or noisy information, leading to degraded generation performance.

\subsubsection{Audio Representations for Retrieval}

Our main framework employs mel-spectrograms as the query modality in the Frame-level Spec--Motion Retrieval (FSMR) module, whereas the motion generator uses representations extracted by a pre-trained audio encoder, such as Wav2Vec2 or HuBERT. To investigate whether this choice introduces a representation mismatch between the retrieval and generation stages, we conduct an additional controlled ablation comparing different audio representations for frame-level audio-to-motion retrieval.

Specifically, we compare mel-spectrogram features with Wav2Vec2 and HuBERT features as the retrieval queries. For a fair comparison, all variants use the same frame-level contrastive learning objective, motion encoder, retrieval database, training split, and retrieval-guided motion generator. Only the input representation and its corresponding audio encoder in the retrieval module are changed. The retrieved motion features are incorporated into the same generator architecture, ensuring that differences in generation performance can be attributed primarily to the retrieval modality.

\begin{figure}[tp]
    \centering
    \includegraphics[width=\linewidth]{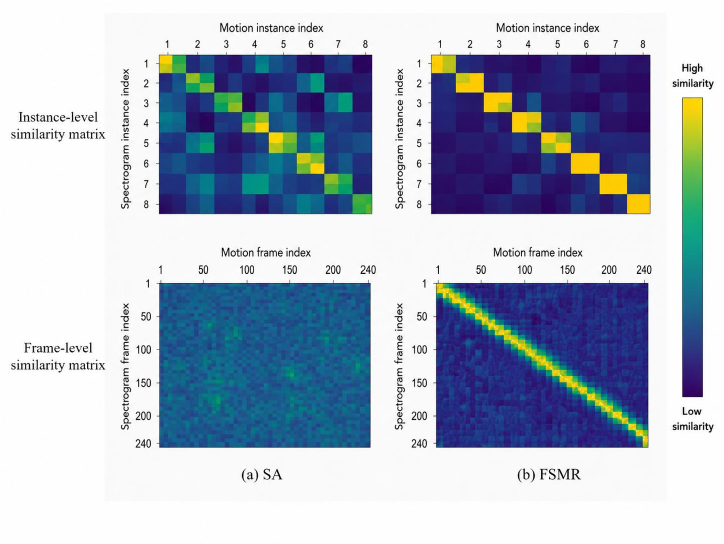}
    \caption{Comparison between SA and FSMR using instance- and frame-level similarity matrices. 
    }
    \label{fig:SA_FSMR}
\end{figure}

\begin{table}[t]
\centering
\resizebox{\columnwidth}{!}{
\begin{tabular}{c|cc|ccc}
\toprule
\multirow{2}{*}{Retrieval Representation}
& \multicolumn{2}{c|}{Retrieval}
& \multicolumn{3}{c}{Generation} \\
\cmidrule(lr){2-3}
\cmidrule(lr){4-6}
& R@1 $\uparrow$
& R@5 $\uparrow$
& FID $\downarrow$
& FGD-L $\downarrow$
& FGD-R $\downarrow$ \\
\midrule
Wav2Vec2 Features
& 49.87 & 81.34 & 3.289 & 0.319 & 0.312 \\
HuBERT Features
& 51.82 & 85.29 & 3.119 & 0.312 & 0.309 \\
Mel-Spectrogram
& 54.02 & 88.62 & 2.985 & 0.281  & 0.278 \\
\bottomrule
\end{tabular}
}
\caption{Ablation study on the audio representation used for frame-level audio-to-motion retrieval. All variants use the same retrieval objective, motion encoder and motion generator. Results are evaluated on the PianoMotion10M validation set with the Hubert-large backbone in the generation stage.}
\label{tab:retrieval-representation}
\end{table}

As shown in Table~\ref{tab:retrieval-representation}, using mel-spectrograms as the retrieval representation consistently outperforms the Wav2Vec2- and HuBERT-based variants across all retrieval and generation metrics. Specifically, the mel-spectrogram-based variant achieves the highest R@1 and R@5 scores of 54.02 and 88.62, respectively, compared with 49.87 and 81.34 for Wav2Vec2 and 51.82 and 85.29 for HuBERT. It also achieves the lowest FID, FGD-L, and FGD-R scores of 2.985, 0.281, and 0.278, respectively. These results demonstrate that mel-spectrograms provide a more effective audio representation for frame-level audio-to-motion retrieval than the pre-trained Wav2Vec2 and HuBERT features, leading to both more accurate retrieval and higher-quality piano hand motion generation.

\subsubsection{Comparison between SA and FSMR}
As shown in Fig.~\ref{fig:SA_FSMR}, SA exhibits relatively scattered similarity distributions at both the instance and frame levels, with high off-diagonal responses and weak temporal correspondence. In contrast, by incorporating frame-level contrastive learning, FSMR concentrates high similarity values along the diagonal at both levels. This clearer diagonal structure indicates that FSMR achieves better temporal alignment between spectrogram and motion representations.

\subsection{Rare Audio Evaluation}
In this section, we present the definition of rareness and qualitative
results for rare samples in the PianoMotion10M validation set.

\begin{figure*}[tp]
    \centering
    \includegraphics[width=\linewidth]{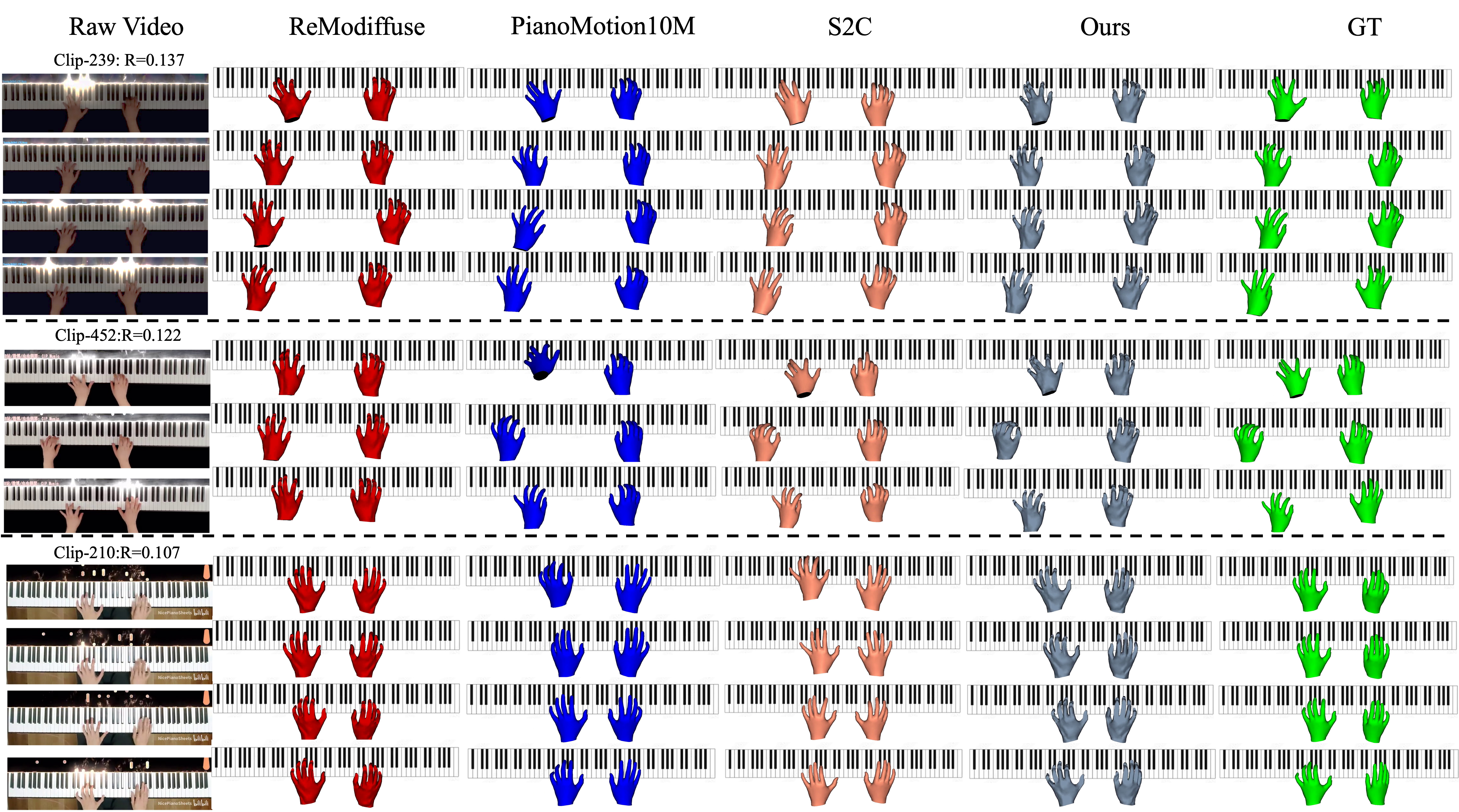}
    \caption{Qualitative generation results for the top 3 rare audio samples, comparing ReSpecMo with ReModiffuse, PianoMotion10M, and S2C. R denotes the rareness of the corresponding input audio.}
    \label{fig:rare_generation}
\end{figure*}

Given an audio prompt $p$, we define its rareness score $r_p$ as
\begin{equation}
r_p
=
1-
\max_i
\left\{
\left\langle
E_A(a_i),
E_A(\mathrm{p})
\right\rangle
\right\}.
\label{eq:rareness}
\end{equation}
where $E_A$ denotes the audio encoder of the HuBERT model~\cite{hsu2021hubert}, $a_i$ denotes an audio sample in the training set, and $\langle \cdot,\cdot \rangle$ represents the cosine similarity between two given vectors. Intuitively, the rareness score is determined by the maximum similarity between the given audio prompt and the training samples. A higher maximum similarity results in a lower rareness score, and vice versa. Furthermore, Fig.~\ref{fig:rare_generation} presents the generated hand motions for the three audio samples with the highest rareness scores, providing additional qualitative results for ReSpecMo on rare audio inputs. The corresponding videos are also provided in the Supplemental Material.


\subsection{Key-Press Accuracy Evaluation}
\begin{figure}[h]
    \centering
    \includegraphics[width=\linewidth]{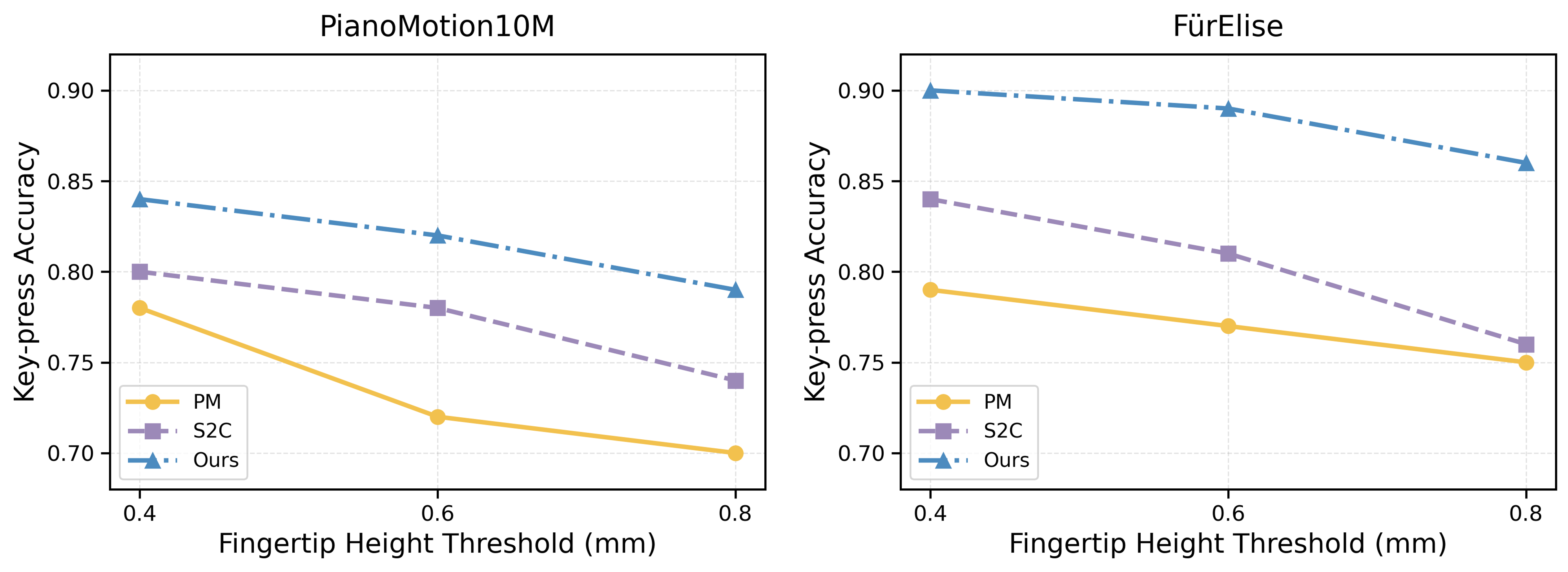}
    \caption{Key-press accuracy under different fingertip height thresholds
    on the PianoMotion10M and FürElise datasets. Higher values indicate
    better performance. PM and S2C denote the PianoMotion \cite{gan2024pianomotion10m} and Separate to Collaborate \cite{liu2025separate} methods, separately.}
    \label{fig:key-press}
\end{figure}

\begin{figure}[h]
    \centering
    \includegraphics[width=\linewidth]{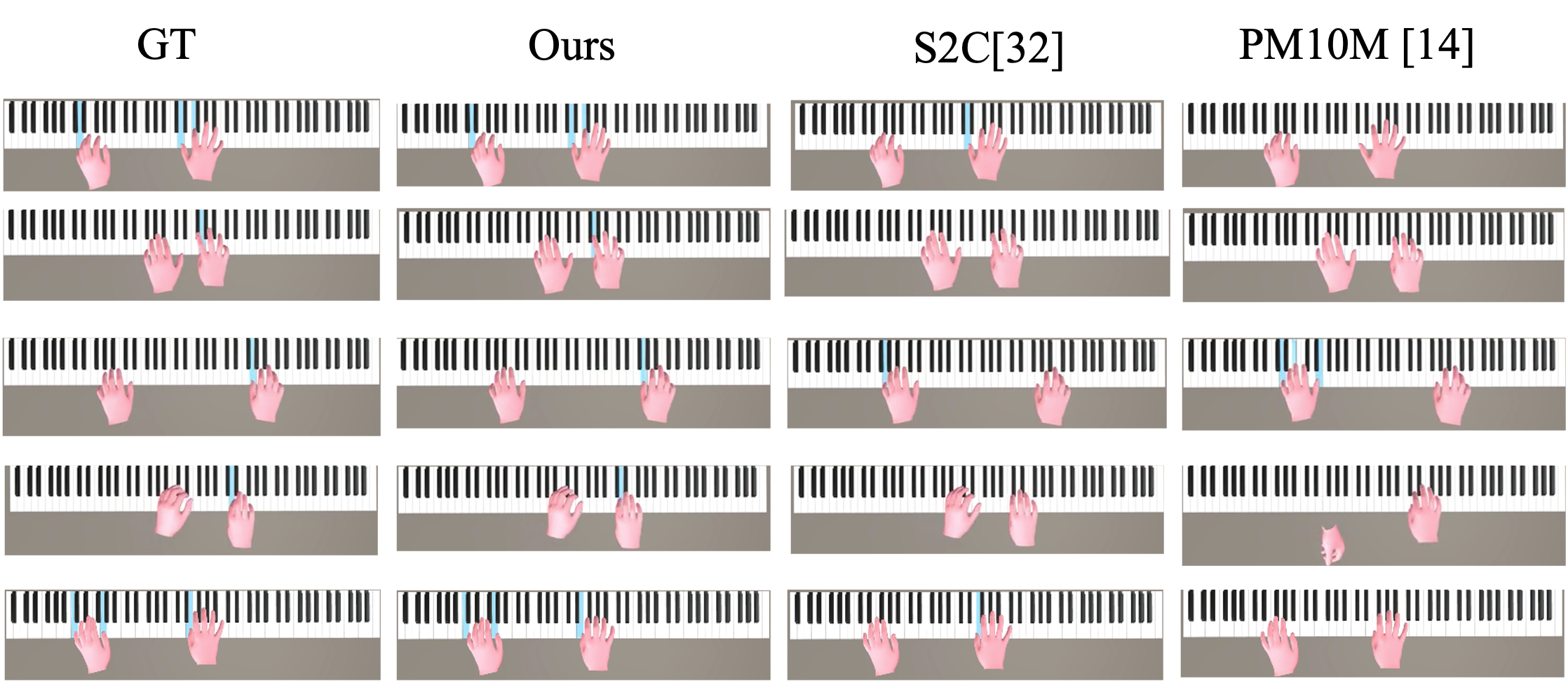}
    \caption{Qualitative results with key-press visualization on the FürElise dataset, comparing PianoMotion10M, Separate to Collaborate, and ReSpecMo.}
    \label{fig:ForElise_key}
\end{figure}

\begin{figure}[h]
    \centering
    \includegraphics[width=\linewidth]{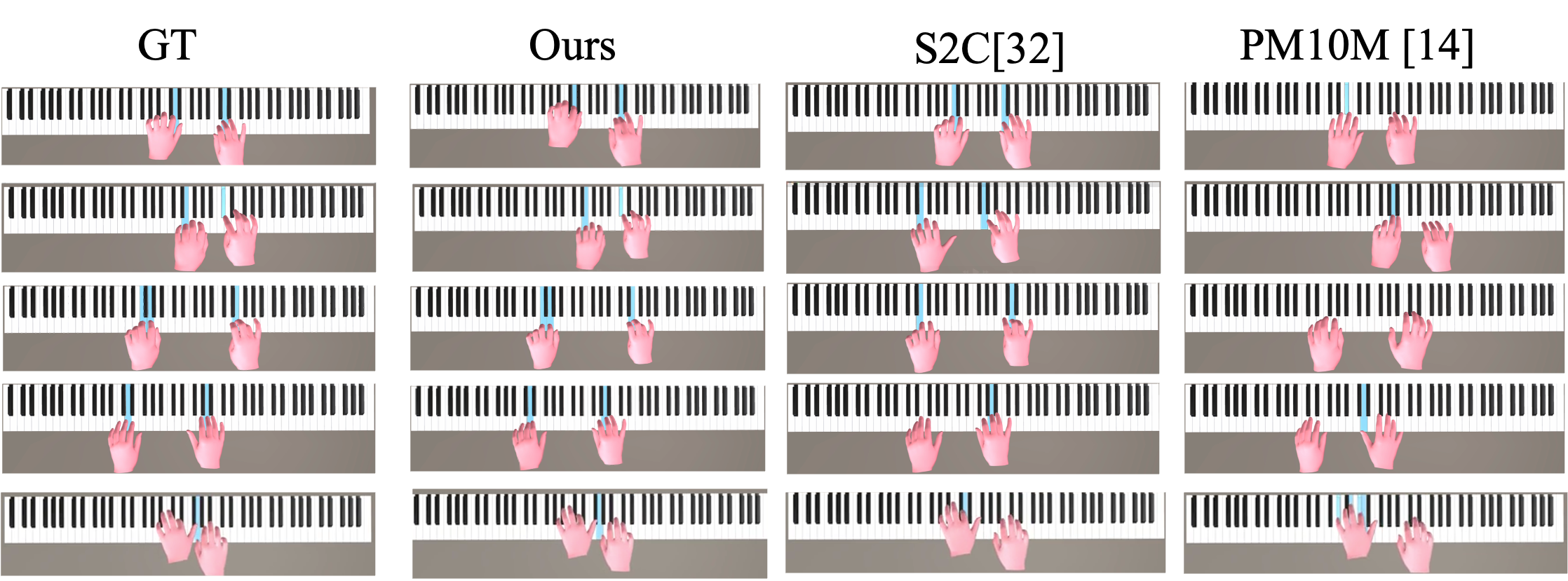}
    \caption{Qualitative results with key-press visualization on the PianoMotion10M dataset, comparing PianoMotion10M, Separate to Collaborate, and ReSpecMo.}
    \label{fig:keyvis}
\end{figure}

To further evaluate the quality of the generated hand poses, we employ a key-press accuracy metric on the PianoMotion10M and FürElise datasets.
FürElise~\cite{wang2024furelise} provides ground-truth key-press states obtained from MIDI. Following FürElise, we also derive the ground-truth key states for PianoMotion10M from MIDI, since MIDI directly indicates whether each piano key is pressed.
For each generated hand motion sequence, we infer the key-press states based on the predicted fingertip positions.
Specifically, a key is regarded as pressed when at least one fingertip is horizontally aligned with the key and its depth falls below a predefined threshold; otherwise, it is regarded as unpressed.
We evaluate key-press accuracy using fingertip height thresholds of 0.400, 0.600, and 0.800 mm, as shown in Fig.~\ref{fig:key-press}.

Key-press accuracy is defined as the proportion of correctly inferred key states over all ground-truth key-press in the entire motion sequence:
\begin{equation}
\mathrm{Key\text{-}press\ Accuracy}
=
\frac{N_{\mathrm{correct}}}{N_{\mathrm{GT}}}.
\label{eq:keypress_accuracy}
\end{equation}
where $N_{\mathrm{correct}}$ denotes the number of correctly predicted key-press events, and $N_{\mathrm{GT}}$ denotes the total number of ground-truth key-press events.

As shown in Fig.~\ref{fig:keyvis}, and Fig.~\ref{fig:ForElise_key}, our method achieves higher key-press accuracy than PianoMotion10M~\cite{gan2024pianomotion10m} and S2C~\cite{liu2025separate}.
For a fair comparison, the same geometric key-state inference procedure and evaluation protocol are applied to the motions generated by all methods.

\begin{figure}[h]
    \centering
    \includegraphics[width=\linewidth]{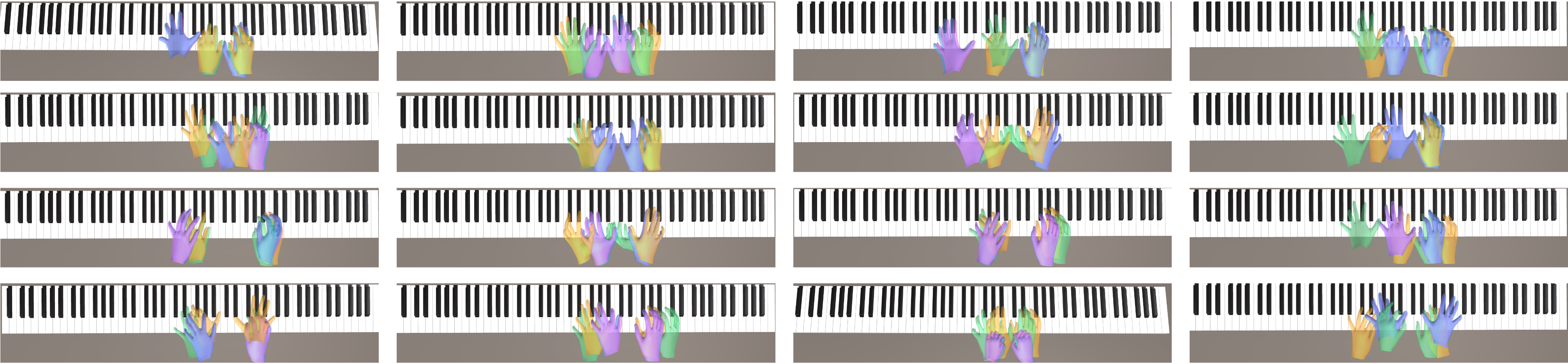}
    \caption{Qualitative results on PianoMotion10M dataset, comparing with PianoMotion10M in yellow, Separate to Collaborate in green and our ReSpecMo in purple. Blue denotes GT.}
    \label{fig:add_PM}
\end{figure}

\begin{figure}[h]
    \centering
    \includegraphics[width=\linewidth]{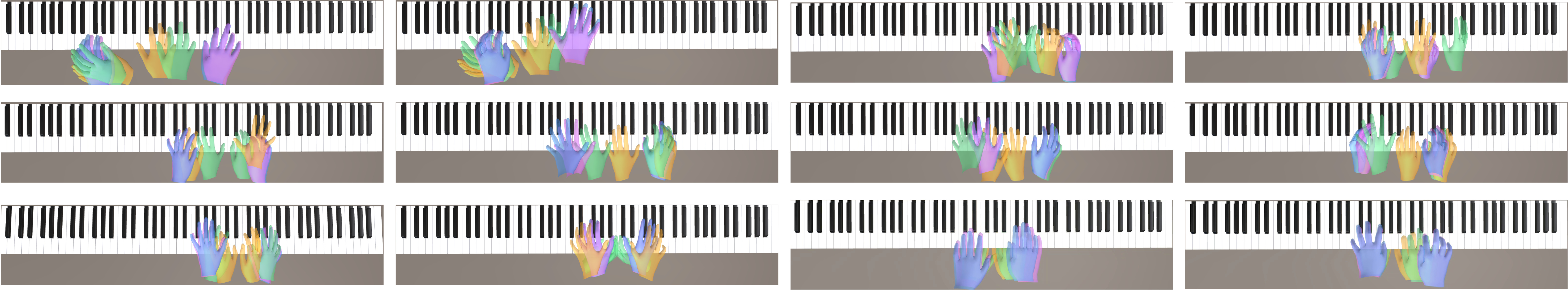}
    \caption{Qualitative results on FürElise dataset, comparing with PianoMotion10M in yellow, Separate to Collaborate in green and our ReSpecMo in purple. Blue denotes GT.}
    \label{fig:add_fur}
\end{figure}

\subsection{User Study}
\begin{figure}[h]
    \centering
    \includegraphics[width=\linewidth]{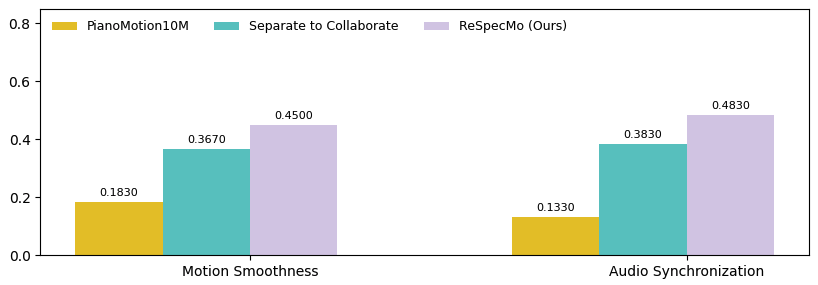}
    \caption{User Study for Piano Hand Motion Generation on PianoMotion10M dataset, comparing with PianoMotion10M \cite{gan2024pianomotion10m}, Separate to Collaborate \cite{liu2025separate} and our ReSpecMo}
    \label{fig:userstudy}
\end{figure}

We conducted a user study by randomly selecting 10 clips from the PianoMotion10M validation set and comparing the generated motions of PianoMotion10M, Separate to Collaborate, and our ReSpecMo. A total of 20 participants evaluated each sample in terms of motion smoothness and synchronization with the audio.

As illustrated in Fig.~\ref{fig:userstudy}, participants consistently favored our method, reporting that ReSpecMo produces the smoothest hand motion and achieves the highest level of audio–motion synchronization, thereby demonstrating the superior perceptual quality of our framework.

\begin{figure*}[t]
    \centering

    \begin{subfigure}{0.9\linewidth}
        \centering
        \includegraphics[width=\linewidth,height=0.5\textheight,keepaspectratio]{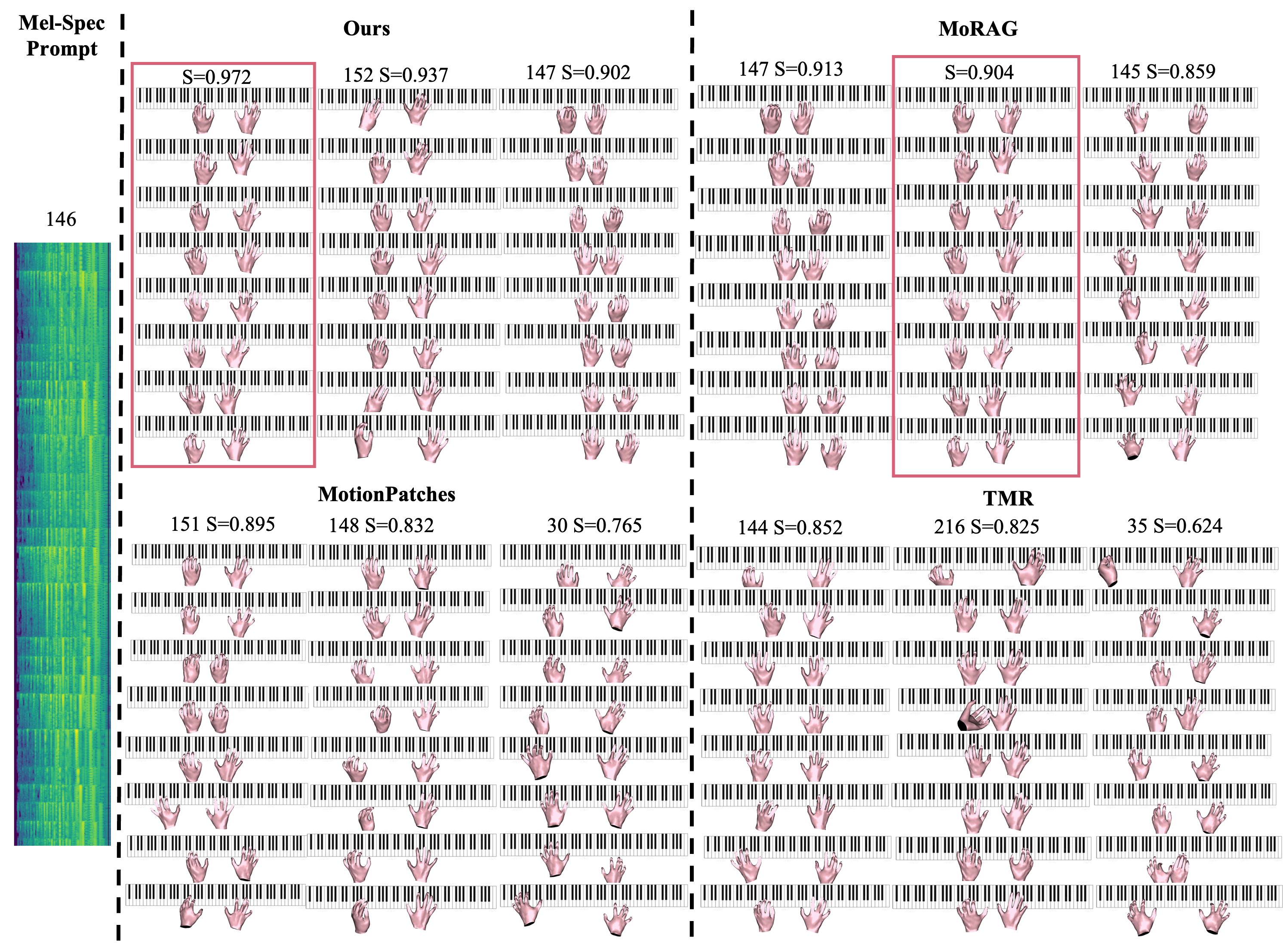}
    \end{subfigure}

    \vspace{1mm}

    \begin{subfigure}{0.9\linewidth}
        \centering
        \includegraphics[width=\linewidth,height=0.5\textheight,keepaspectratio]{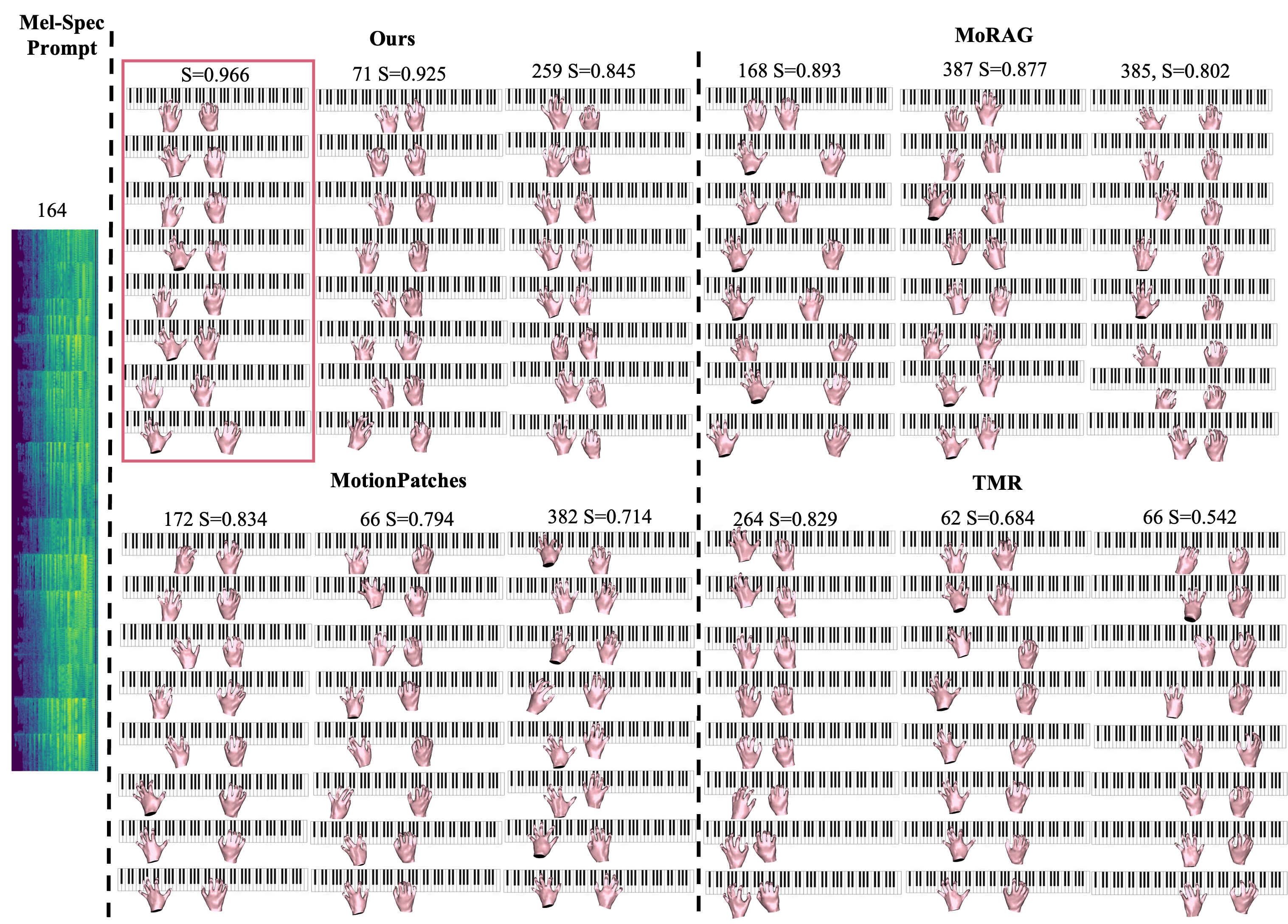}
    \end{subfigure}

    \caption{Qualitative results for Spectrogram-to-Motion retrieval on PianoMotion10M valid set. Compared with other methods, FSMR successfully retrieves ground-truth motion sequences that match the spectrogram prompt with the highest similarity in the top-3 retrieval results. Here, S denotes the similarity score, where higher values indicate stronger correspondence between the retrieved motion and the mel-spectrogram prompt. The red bounding box highlights the successful retrieval of ground-truth.}
    \label{fig:S2M}
\end{figure*}

\begin{figure*}[tp]
    \centering
    \includegraphics[width=\linewidth]{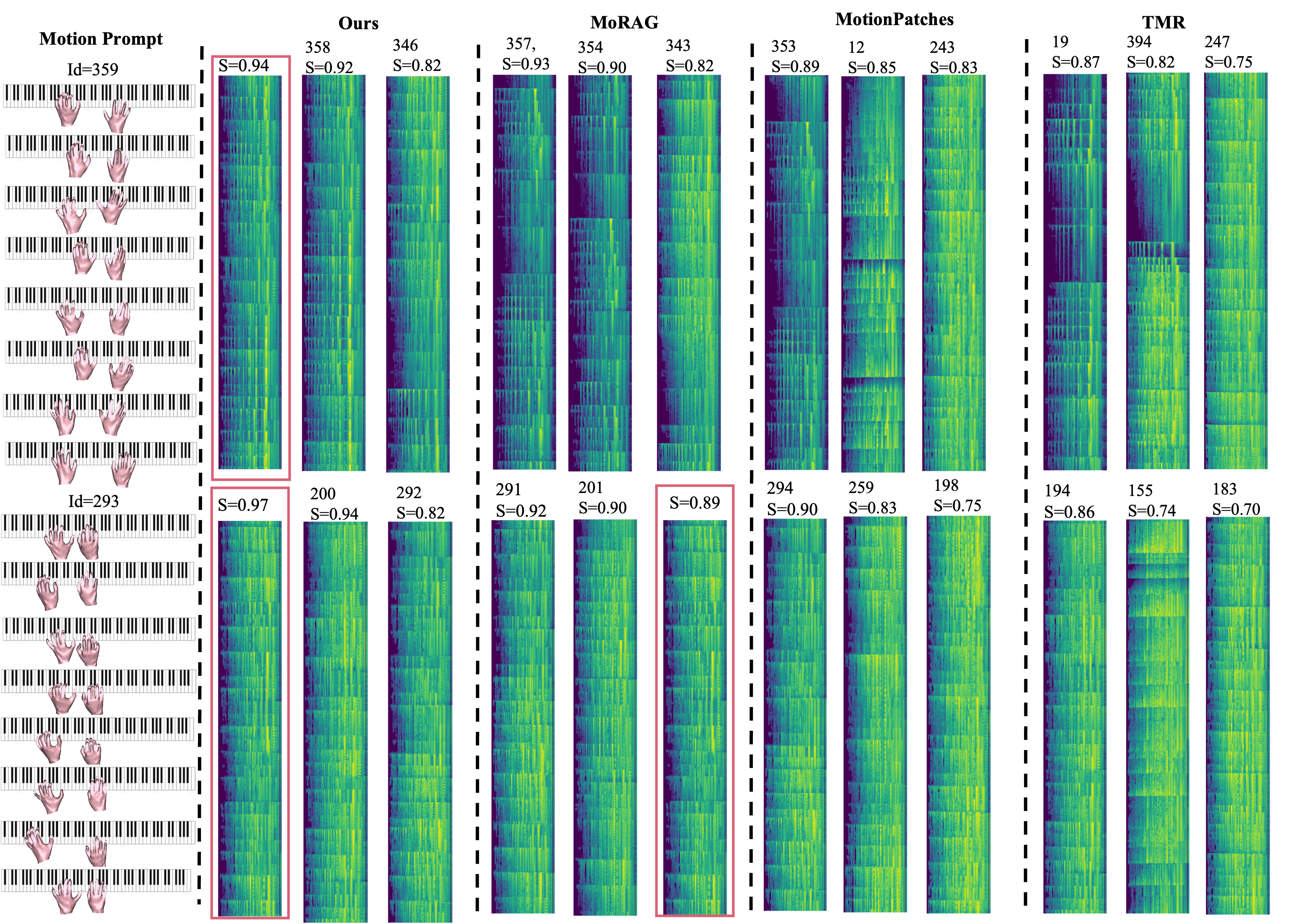}
    \caption{Qualitative results for Motion-to-spectrogram retrieval on PianoMotion10M valid set.  All Mel-spectrograms are computed from audio waveforms using STFT and Mel filter banks. Compared with other approaches, FSMR retrieves the ground-truth spectrograms that match the hand motion prompt with the highest similarity in the top-3 retrieval results. S represents the similarity score, with higher values indicating stronger correspondence between the retrieved spectrogram and the input motion sequence. The red bounding box highlights the successful retrieval of ground-truth.}
    \label{fig:m2s}
\end{figure*}

\subsection{Qualitative Results for Spec--Motion Retrieval}
We evaluate spectrogram-to-motion retrieval and motion-to-spectrogram retrieval on the PianoMotion10M validation set. For a fair comparison, all methods report their respective top-3 retrieval results. As illustrated in Fig.~\ref{fig:S2M}, FSMR retrieves the ground-truth motion sequence with the highest similarity to the input spectrogram. Similarly, Fig.~\ref{fig:m2s} shows that FSMR retrieves the corresponding ground-truth spectrogram that best matches the input hand motion. 

\subsection{Additional Qualitative Results for Overlaid Piano Hand Motion}

We provide additional qualitative comparisons of overlaid piano hand motions on the PianoMotion10M and FürElise datasets in Fig.~\ref{fig:add_PM} and Fig.~\ref{fig:add_fur}, respectively. The overlaid results allow direct comparison of the generated hand positions and poses with the ground truth. ReSpecMo more closely matches the ground truth, while PianoMotion10M and Separate to Collaborate exhibit larger spatial deviations and unnatural hand poses.

\end{document}